%% file: main.tex
\PassOptionsToPackage{dvipsnames}{xcolor}
\PassOptionsToPackage{hypertexnames=false}{hyperref}
\documentclass{referstream}
\usepackage{amsmath,amssymb,booktabs,graphicx}
\usepackage[font=footnotesize,skip=3pt,subrefformat=parens]{subcaption}
\usepackage{xspace}
\usepackage[shortlabels,inline]{enumitem}
\setlist[itemize]{noitemsep,leftmargin=*,topsep=0em}
\input{preamble}
\usepackage{float}
\usepackage{placeins}
\usepackage{wrapfig}
\newcommand{\EnsureFigureSpace}[1]{%
  \par\ifdim\dimexpr\pagegoal-\pagetotal\relax<#1\newpage\fi}
\usepackage[capitalize]{cleveref}
\crefname{section}{Sec.}{Secs.}
\Crefname{section}{Section}{Sections}
\crefname{table}{Tab.}{Tabs.}
\Crefname{table}{Table}{Tables}
\input{cvpr_compat}

\title{EasySwitch: Flexible Reference Switching for Long-Horizon Consistent Streaming Avatars}
\author{%
  Guangyuan Li\textsuperscript{1,3},\quad
  Shuolin Xu\textsuperscript{2,3},\quad
  Xiaoda Yang\textsuperscript{1},\quad
  Lei Zhao\textsuperscript{1,*},\\[2pt]
  Wei Xing\textsuperscript{1},\quad
  Xiaobin Hu\textsuperscript{3,*},\quad
  Shuicheng YAN\textsuperscript{3}}
\affiliations{%
  \mbox{\textsuperscript{1}Zhejiang University\quad
  \textsuperscript{2}Bournemouth University\quad
  \textsuperscript{3}National University of Singapore}\\[2pt]
  project page: \href{https://guangyuankk.github.io/easyswitch/}{https://guangyuankk.github.io/easyswitch/}\\[2pt]
  \textsuperscript{*}Corresponding authors.}
\hypersetup{pdfauthor={Guangyuan Li, Shuolin Xu, Xiaoda Yang, Lei Zhao, Wei Xing, Xiaobin Hu, Shuicheng YAN}}

\begin{document}
% Use one line of the first-page top margin for the project link.
\vspace*{-14pt}
\maketitle

% Keep the original teaser-before-abstract order.
\begingroup
\centering
\captionsetup{width=\textwidth}
\noindent\includegraphics[width=\textwidth]{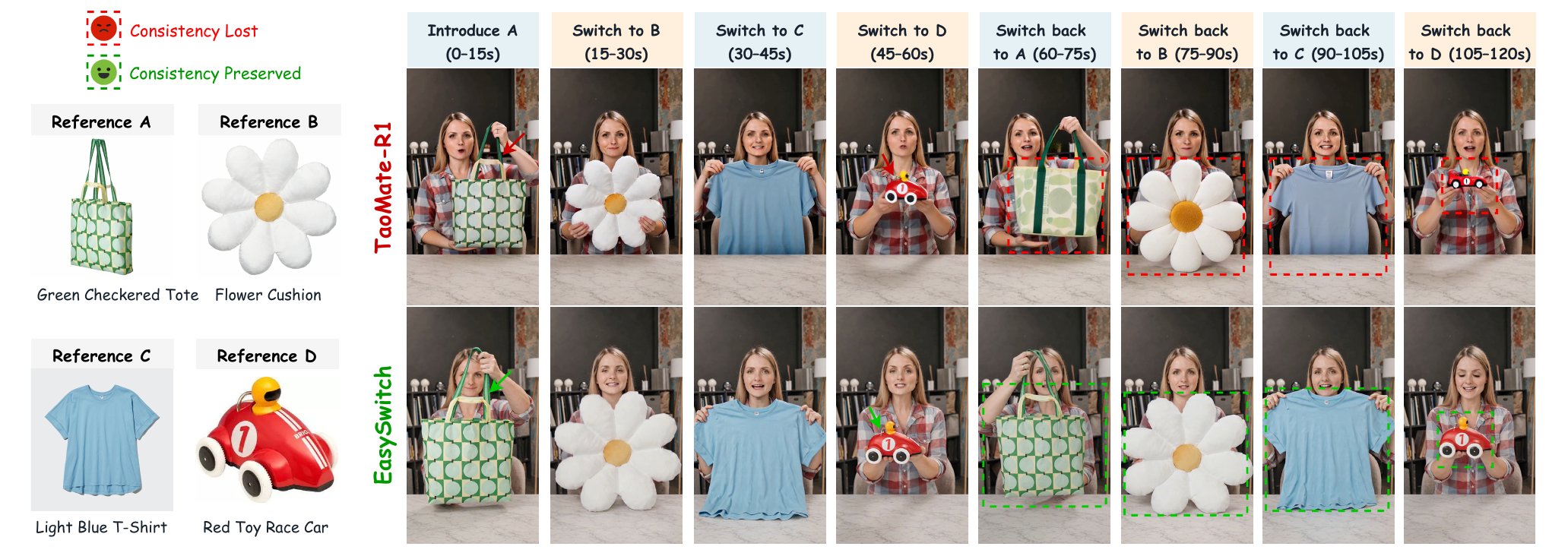}\par
    \vspace{-8pt}
    \captionof{figure}{Long-horizon reference switching and revisiting with EasySwitch. The left shows four reference images, and the right shows a 120-second A$\rightarrow$B$\rightarrow$C$\rightarrow$D$\rightarrow$A$\rightarrow$B$\rightarrow$C$\rightarrow$D interaction sequence in 15-second stages. The rows compare TaoMate-R1 (top) and EasySwitch (bottom). Compared with TaoMate-R1, EasySwitch maintains more consistent reference subject appearance across repeated switches and revisits. Red and green dashed boxes indicate regions with lost and preserved reference consistency, respectively.}
    \label{fig:easyswitch_teaser}

\endgroup
\vspace{8pt}

\input{sec/0_abstract}

\input{sec/1_intro}
\input{sec/2_method}
\input{sec/3_exp}
\input{sec/4_conclusion}

\section*{LLM Usage Statement}
We used OpenAI ChatGPT to refine author-produced text and annotations and generate virtual human assets. The authors carefully reviewed and verified all AI-assisted content. All scientific ideas, methods, results, and conclusions were developed and validated by the authors. We take full responsibility for the final content of this work.

\FloatBarrier
{
    \small
    \setlength{\bibsep}{2pt}
    \bibliographystyle{ieeenat_fullname}
    \bibliography{main}
}

\input{sec/X_suppl}

\end{document}

%% file: preamble.tex
\usepackage{colortbl}
\usepackage{multirow}

%% file: sec/0_abstract.tex
\begin{abstract}
Although existing streaming avatar methods support continuous audio-visual generation, they still face challenges in applications such as e-commerce advertising.
These applications require avatars to switch between reference subjects and faithfully reproduce them when revisited, while maintaining avatar and background consistency.
However, reference subject information may be lost as temporal context evolves, and its use during generation may unintentionally alter the avatar or background, leading to long-horizon inconsistency.
To address these challenges, we propose EasySwitch, which decouples persistent reference storage from content-dependent reference use.
Specifically, we design a persistent reference memory that retains semantic and appearance features by reference ID across video chunks.
Meanwhile, we introduce a content-adaptive reference modulator that selectively fuses these features according to the content being generated.
We construct EasySwitch-bench to evaluate reference switching and revisiting.
Experiments on this benchmark and two public datasets show improved reference fidelity, avatar similarity, and visual quality over the evaluated baselines.
Our code will be made publicly available.
\end{abstract}

%% file: sec/1_intro.tex
\section{Introduction}
\label{sec:intro}
A streaming avatar may be asked to present an object, switch to another, and later show the first object again in applications such as e-commerce advertising. When the original object returns, it should retain its appearance, while the avatar and surrounding scene remain consistent throughout the interaction. For example, after presenting a light blue T-shirt and then a toy car, the avatar should be able to show the same T-shirt again without changing its own clothing or facial appearance. To do so, the model must remember the T-shirt even while it is absent from the video. When the T-shirt is requested again, its reference features should guide its appearance without unintentionally changing the avatar or background. Fig.~\ref{fig:easyswitch_teaser} illustrates this requirement through repeated reference switching and revisiting over a 120-second sequence.

Recent advances in reference-driven character animation~\cite{hu2024animateanyone,xu2024magicanimate,zhang2025mimicmotion} and audio-driven portrait generation~\cite{wei2024aniportrait,tian2024emo,wang2024vexpress,xu2024vasa,xu2024hallo} have improved appearance preservation, motion control, and speech synchronization. Streaming methods~\cite{gan2026taomate,huang2025liveavatar,song2026interactiveavatar,sun2025streamavatar} further support continuous synthesis through temporal memory, reference anchoring, and mechanisms for responding to evolving instructions. Reference-conditioned human-object generation~\cite{xu2024anchorcrafter} also enables avatars to interact with supplied subjects. However, preserving an avatar over time and reproducing a currently visible subject do not by themselves ensure reliable reference reuse after intervening interactions. A model may continue displaying the previous subject, mix attributes from different references, or reproduce the requested subject with altered details. \emph{The central question is therefore how to keep earlier references accessible while controlling their effect on the evolving video}.

This question involves two distinct requirements. A reference subject's identity and appearance should persist across interactions, whereas its visibility, pose, and relationship to the avatar depend on the current instruction.  When a T-shirt is revisited, retaining its original reference features helps recover its appearance, but reference storage alone can still introduce changes to the avatar's clothing and facial details. This suggests that making reference information available is necessary but insufficient: the generator must also regulate how that information is used. Our key insight is to decouple persistent reference storage from content-dependent use, retaining original cues across chunks while adapting their influence to the current generation state.

Based on this principle, we propose EasySwitch, a streaming avatar generation framework for reference switching and revisiting.
At each interaction, the requested reference, action prompt, and speech text condition the next video chunk.
The previous chunk's final frame and audio tail condition audio-visual continuation, while persistent reference encodings keep earlier subjects accessible.

Specifically, Persistent Reference Memory stores complementary semantic and local appearance features under a unique reference ID. Each reference is encoded when first registered, and its stored features remain fixed rather than being overwritten by generated content. Introducing a new reference therefore leaves earlier entries available for reuse. When a previously shown subject is requested again, its features can be recalled directly by ID without re-encoding the reference image or reconstructing its appearance from the intervening video.
To regulate the influence of these features, we introduce a Content-Adaptive Reference Modulator. Queries from the current video features attend to the selected reference features, and a content-dependent gate controls their contribution to each generated video token. Reference refinement and residual scaling further regulate this integration, allowing reference cues to support the requested subject and its interactions while limiting unintended changes to the avatar and background. To support efficient streaming, we use Teacher-Guided Endpoint Distillation to train the modulator for three-step video sampling while keeping the remaining model parameters frozen.
Our main contributions are as follows:
\begin{itemize}
    \item We propose EasySwitch, a streaming avatar generation framework built on the principle of decoupling persistent reference storage from content-dependent reference use. It maintains reference, avatar, and scene consistency during switching and revisiting, with Teacher-Guided Endpoint Distillation enabling few-step generation.
    \item We introduce Persistent Reference Memory, which retains semantic and appearance features by reference ID independently of evolving video context, enabling recall of previously introduced subjects across chunks.
    \item We design a Content-Adaptive Reference Modulator that selectively fuses recalled features through gated attention and controlled residual fusion, balancing reference fidelity with avatar and background consistency.
    \item We introduce EasySwitch-bench to evaluate reference switching and revisiting across successive interactions. Results on this benchmark, HOIVG-Bench~\cite{zhou2026omnishow}, and AnchorCrafter-test~\cite{xu2024anchorcrafter} show improved reference fidelity and avatar similarity over the evaluated baselines.
\end{itemize}

\begin{figure*}[tbp]
    \centering
    \includegraphics[trim=0bp 3bp 0bp 10bp,clip,width=\textwidth]{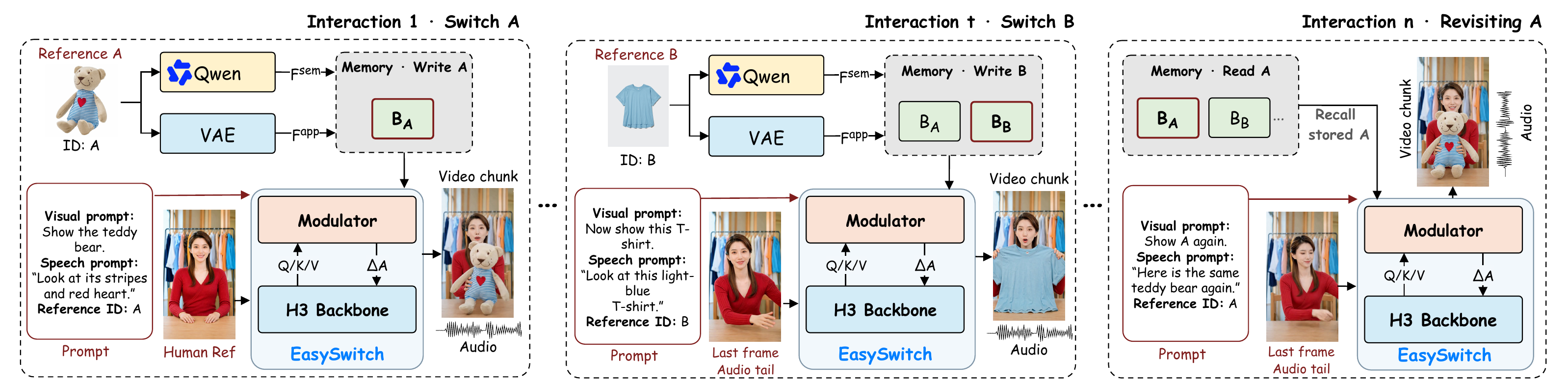}
    \par
    \caption{EasySwitch overview. Qwen and a VAE encode new references stored by ID in Persistent Reference Memory. A$\rightarrow$B$\rightarrow$A shows switching and recall. Visual and speech prompts guide generation. The Content-Adaptive Reference Modulator fuses selected reference and current H3 features. The prior chunk's final frame and audio tail support continuation.}
    \label{fig:easyswitch_overview}
    \par
\end{figure*}

\section{Related Work}
\label{sec:related_work}

\subsection{Reference-Conditioned Human Generation}
\label{sec:reference_conditioned_generation}
Reference-conditioned human generation~\cite{hu2024animateanyone,xu2024magicanimate,guo2024liveportrait,ma2024followyouremoji,tian2024emo,tian2025emo2,liu2024anitalker,he2024idanimator,ki2025float,lin2025cyberhost,jiang2025loopy,xu2026referstream,meng2025echomimicv2} aims to preserve identity and appearance under pose, audio, or text control.
MimicMotion~\cite{zhang2025mimicmotion} uses confidence-aware pose guidance for smooth motion synthesis.
HumanDiT~\cite{gan2025humandit} uses pose guidance and prefix-latent references for long-form animation.
For portraits, HunyuanPortrait~\cite{xu2025hunyuanportrait} separates motion from identity through implicit motion conditions.
Hallo2~\cite{cui2025hallo2} supports long-duration, high-resolution audio-driven portrait animation.
% OmniHuman-1~\cite{lin2025omnihuman} supports multiple driving modalities through mixed motion-condition training.
Sonic \cite{ji2025sonic} uses global audio perception for expressive and temporally consistent portrait animation.
AnchorCrafter~\cite{xu2024anchorcrafter} models reference appearance and human--object motion for controllable interactions.
MiniMax-H3 ~\cite{minimax_h3} supports joint audio-video generation conditioned on text and multimodal references.
However, preserving visible subjects does not ensure consistent appearance when they leave and later reappear.
We preserve reference features across chunks and adapt their use to current content.

\subsection{Streaming Avatar Generation}
\label{sec:streaming_avatar_generation}
Streaming avatar generation~\cite{xu2024vasa,li2025ditto,chern2025livetalk,zhen2025teller,zhu2025infp,zheng2024memo,low2025talkingmachines,du2025rap,zhang2025musetalk,li2026personalive,chu2026unils,li2026hallolive,zhu2026omniliveavatar,ki2026avatarforcing,gan2026taomate} targets low-latency synthesis under evolving audio, text, or interactive inputs.
StreamAvatar~\cite{sun2025streamavatar} uses a reference sink, anchored positional encoding, and consistency-aware refinement.
LiveAvatar~\cite{huang2025liveavatar} pairs adaptive attention anchoring with timestep-parallel inference.
SoulX-FlashTalk~\cite{shen2025soulxflashtalk} uses within-chunk bidirectional attention and retrospective self-correction.
JoyAI-Video-Edit~\cite{xiao2026joyai} combines autoregressive diffusion and distillation for real-time, open-ended video editing.
InteractiveAvatar~\cite{song2026interactiveavatar} integrates long-short visual memory, intent reasoning, and cache switching.
FastH3 Omni~\cite{fastvideo_fasth3_omni} generates video and synchronized audio from text and multimodal references with eight transformer evaluations.
TaoMate-R1~\cite{gan2026taomate} assigns separate low-rank adapters to scene establishment and continuation for streaming multi-reference generation.
However, existing methods can exhibit appearance drift or unintended avatar and background changes during reference subject entry, exit, and revisiting.
We retain reference encodings by ID across chunks and adapt their fusion to current video content as interaction conditions evolve.

%% file: sec/2_method.tex
\section{Methodology}

\begin{figure*}[tbp]
    \centering
    \includegraphics[trim=0bp 76bp 0bp 13bp,clip,width=\textwidth]{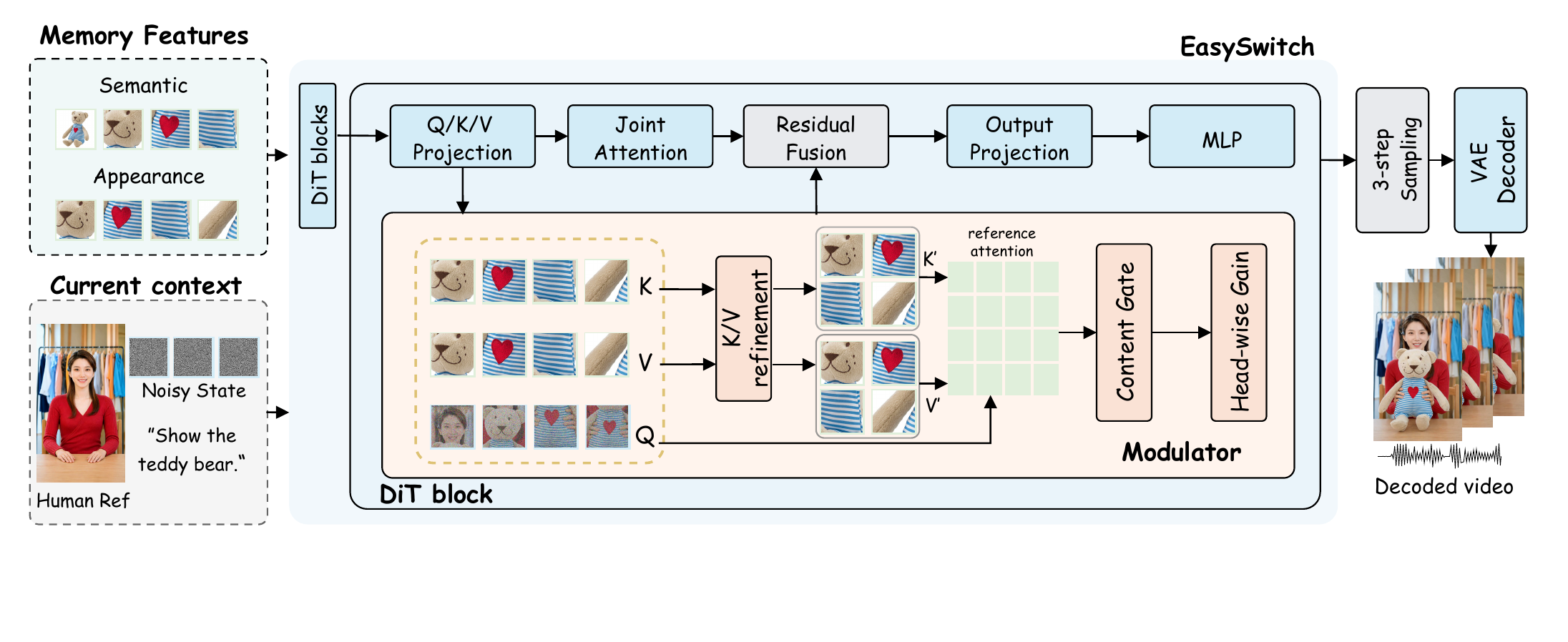}
    \par
    \caption{Content-Adaptive Reference Modulator. From selected reference encodings and current context, H3 computes video queries $Q$ and reference keys/values $K,V$. K/V refinement, reference attention, content gating, and head-wise gain produce a reference residual. After scaling and fusion with joint attention output, the features pass through subsequent layers for few-step generation.}
    
    \label{fig:reference_memory_adapter}
\end{figure*}

We present EasySwitch for reference switching and revisiting in streaming avatar generation.
Temporal continuity and avatar consistency alone do not ensure faithful reuse of earlier reference subjects.
Reference information may be lost as temporal context evolves, causing identity and appearance drift, while reference conditioning may unintentionally alter the avatar or background.
Our insight is that reference identity and appearance should persist across interactions, whereas reference use should adapt to current content.
We therefore decouple persistent reference storage from content-dependent fusion.
As shown in Fig.~\ref{fig:easyswitch_overview}, the model takes an avatar reference, visual action prompts, speech text, and reference images with IDs.
The Persistent Reference Memory registers references by ID and stores Qwen visual semantic and VAE local appearance features, retaining A while B is shown in A$\rightarrow$B$\rightarrow$A.
The Content-Adaptive Reference Modulator selectively fuses the retrieved features with current video features through gated reading.
The previous chunk's final frame and audio tail support audio-visual continuation.
To adapt this reference fusion to low-latency, few-step generation, Teacher-Guided Endpoint Distillation supervises each update with a multi-step teacher endpoint computed from the same baseline state.

% Queue the main results early; LaTeX places these floats on subsequent pages.

\EnsureFigureSpace{235pt}
\subsection{Persistent Reference Memory}
\label{sec:reference_memory_bank}

\begin{wrapfigure}{l}{0.48\textwidth}
    \centering
    \includegraphics[trim=0bp 11bp 0bp 14bp,clip,width=\linewidth]{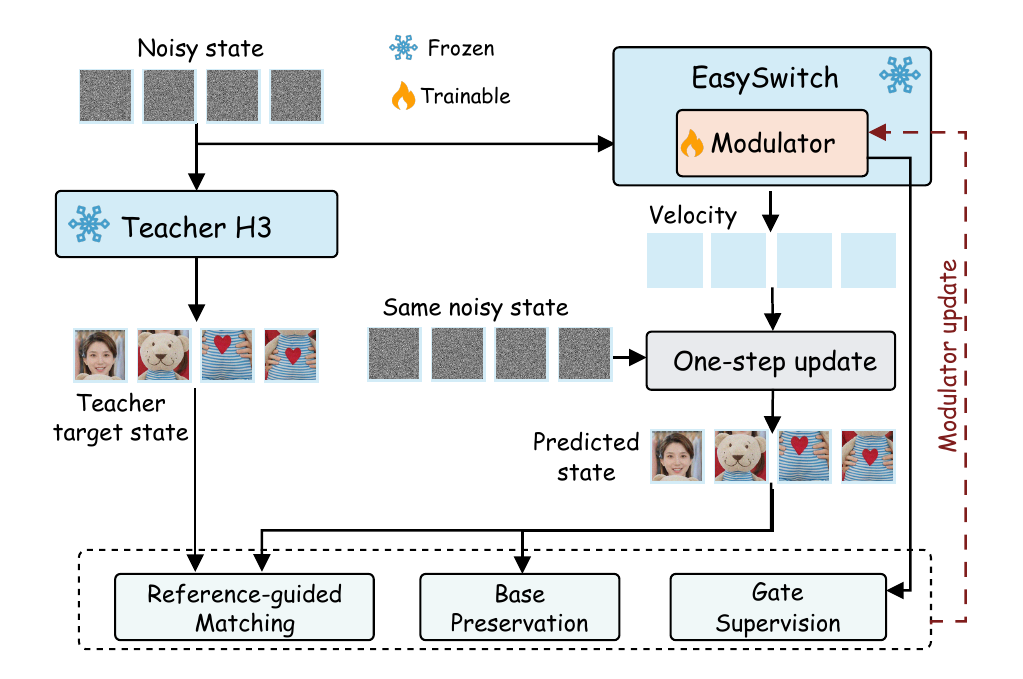}
    \par
    \caption{Teacher-Guided Endpoint Distillation. Teacher H3 and EasySwitch share a few-step baseline state. H3's multi-step endpoint at the next student noise level supervises one EasySwitch update using its predicted velocity.}
    \par
    \label{fig:endpoint_distillation}
\end{wrapfigure}

As temporal context evolves, information about an earlier reference subject may be lost, leading to identity and appearance drift upon revisiting.
Our insight is that its identity and appearance cues should remain available even after it leaves the frame.
We therefore organize reference features into a persistent memory indexed by reference ID and maintain it independently of generated history.
Entries remain available for recall after reference switches, while the Content-Adaptive Reference Modulator regulates how they are used during ongoing generation.

\begin{figure*}[tbp]
    \centering
    \includegraphics[trim=0bp 17bp 0bp 17bp,clip,width=\textwidth]{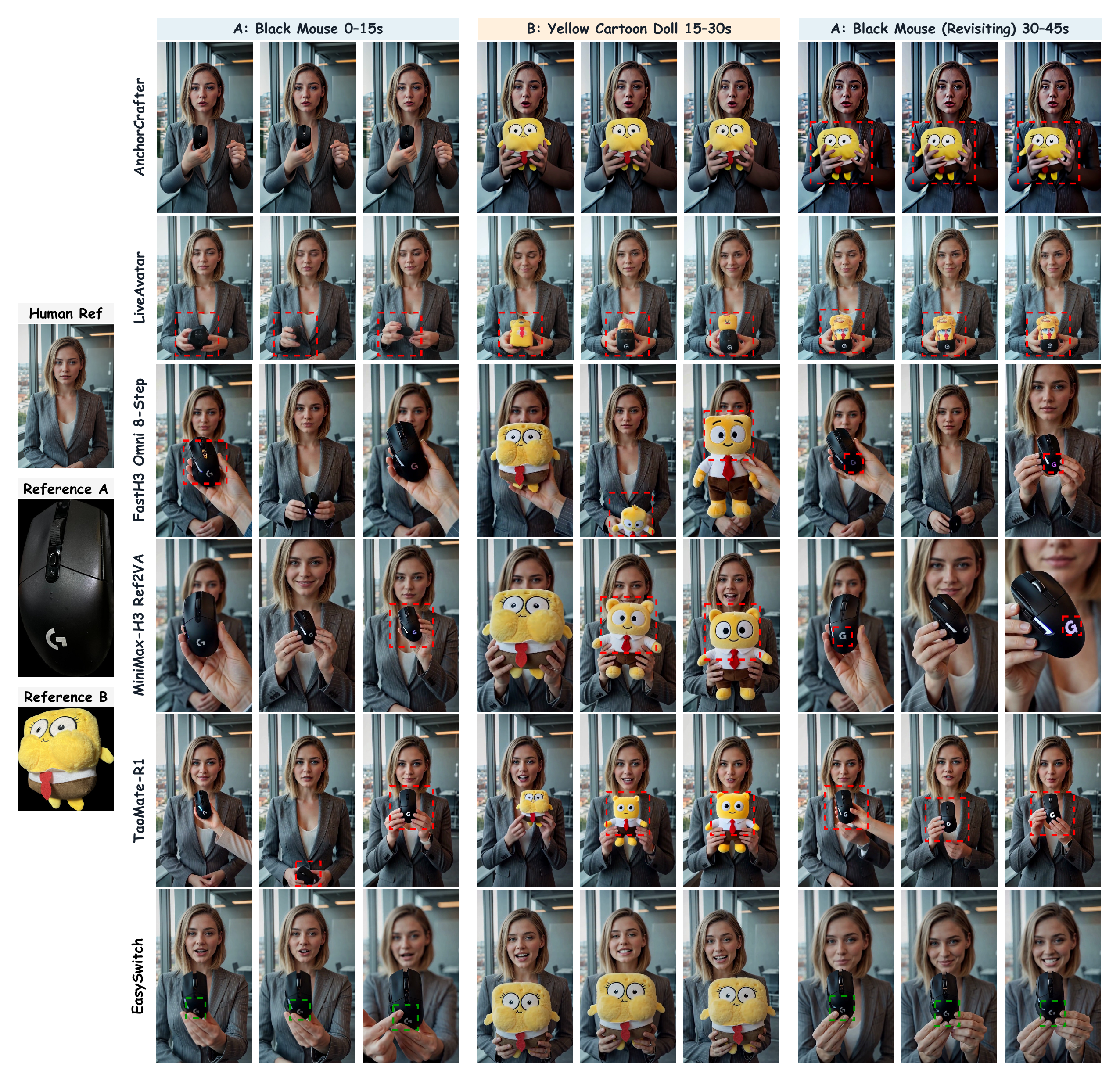}
    \par
    \caption{Qualitative comparisons of reference switching and revisiting. The left panel shows the human reference and references A (black computer mouse) and B (yellow cartoon doll). The right shows A (0--15\,s), B (15--30\,s), and A revisited (30--45\,s). Red dashed boxes highlight generation defects, and green dashed boxes mark local appearance details preserved by EasySwitch when revisiting A.}
    \par
    \label{fig:qualitative_comparison}
\end{figure*}

Let $\mathbf{I}_p$ denote the reference image with ID $p$.
Frozen Qwen and VAE encoders $E_Q$ and $E_V$ extract its visual semantic and local appearance features:
$\mathbf{F}_p^{\mathrm{sem}}=E_Q(\mathbf{I}_p),\quad \mathbf{F}_p^{\mathrm{app}}=E_V(\mathbf{I}_p).$
We store the feature pair as entry $\mathcal B_p$ in the memory for chunk $t$,
\begin{equation}
\mathcal B_p=(\mathbf{F}_p^{\mathrm{sem}},\mathbf{F}_p^{\mathrm{app}}),\quad \mathcal M_t=\{p\mapsto\mathcal B_p\mid p\in\mathcal P_t\},
\label{eq:reference_bank}
\end{equation}
where $\mathcal P_t$ contains the IDs registered before generating chunk $t$.
We register a supplied reference $\mathbf{I}_p$ only when its ID is new,
\begin{equation}
\mathcal M_t=
\begin{cases}
\mathcal M_{t-1}\cup\{p\mapsto\mathcal B_p\},
&p\notin\mathcal P_{t-1},\\
\mathcal M_{t-1},&\text{otherwise}.
\end{cases}
\label{eq:reference_registration}
\end{equation}
Without a new reference, the memory remains unchanged.
Registered entries stay fixed, and generated frames are not written back.
In A$\rightarrow$B$\rightarrow$A (Fig.~\ref{fig:easyswitch_overview}), registering B preserves A for recall without re-encoding.
For requested ID $p_t\in\mathcal P_t$, visual action prompt $u_t^{\mathrm{vis}}$, and speech text $u_t^{\mathrm{sp}}$, we retrieve its entry and assemble the generation conditions as
\begin{equation}
\mathcal R_t=\mathcal M_t[p_t],\; c_t=\operatorname{Compose}\!(u_t^{\mathrm{vis}},u_t^{\mathrm{sp}},c_t^{\mathrm{ctx}},\mathcal R_t).
\label{eq:reference_conditioning}
\end{equation}
Here, $\operatorname{Compose}$ combines semantic features with current action and speech texts.
Exit requests retain $p_t$, while action prompts specify the subject's visibility.
The context $c_t^{\mathrm{ctx}}$ contains the previous chunk's last frame and audio tail.

\subsection{Content-Adaptive Reference Modulator}
\label{sec:reference_memory_adapter}

Reference conditioning may unintentionally alter the avatar or background despite reference retention across chunks.
Our insight is to regulate reference contributions according to current video content as subjects and interactions change.
Selective fusion aims to balance reference fidelity with avatar and background consistency.
We introduce a Content-Adaptive Reference Modulator into H3's DiT block, as shown in Fig.~\ref{fig:reference_memory_adapter}.
The modulator refines reference keys and values, performs reference attention and gated fusion, and adds its residual to the joint attention output.

At denoising step $k$ of chunk $t$, H3 computes attention features from current state $\mathbf{x}_{t,k}$ and conditions $c_t$.
Let $\mathbf{Q},\mathbf{A}$ denote queries and joint attention output for video tokens being generated, and $\mathbf{K},\mathbf{V}$ the selected reference image's keys and values.
Indices $i$, $j$, and $h$ denote reference tokens, video tokens being generated, and attention heads, respectively.
We adapt $\mathbf{K},\mathbf{V}$ for reading through bounded residual refinement.
For token $i$, a shared two-layer SiLU MLP $f_{\mathrm{ref}}$ maps normalized, concatenated key and value features to $\mathbf{z}_i$, followed by separate correction projections,
\begin{equation}
\begin{aligned}
\mathbf{z}_i&=f_{\mathrm{ref}}\!\left([
\operatorname{LN}(\mathbf{K}_i);
\operatorname{LN}(\mathbf{V}_i)]\right),\\
\mathbf{U}'_{i,h}&=\mathbf{U}_{i,h}+\eta r^U_{i,h}
\tanh\!\left([\mathbf{W}_U\mathbf{z}_i]_h\right).
\end{aligned}
\label{eq:reference_refinement}
\end{equation}
Here, $\mathbf{U}\in\{\mathbf{K},\mathbf{V}\}$ and $\mathbf{U}'_{i,h}$ denotes its refined features.
The scale $r^U_{i,h}=\max(\operatorname{RMS}(\mathbf{U}_{i,h}),\epsilon)$ measures token $i$'s magnitude in head $h$, with constant $\epsilon$ ensuring numerical stability.
The operators $\operatorname{LN}$ and $\operatorname{RMS}$ denote layer normalization and root mean square, respectively.
The notation $[\cdot;\cdot]$ denotes feature concatenation, and $[\cdot]_h$ selects head $h$.
The learnable projection $\mathbf{W}_U$ predicts corrections with relative magnitude controlled by $\eta$.
The residual form retains the input reference representation while bounding the corrections.
Video queries $\mathbf{Q}$ then read the refined $\mathbf{K}',\mathbf{V}'$ through reference attention,
\begin{equation}
\mathbf{R}_h=\operatorname{RefAttn}(\mathbf{Q}_h,\mathbf{K}'_h,\mathbf{V}'_h),
\label{eq:reference_attention}
\end{equation}
% $\mathbf{R}_h=\operatorname{RefAttn}(\mathbf{Q}_h,\mathbf{K}'_h,\mathbf{V}'_h),$
where $\operatorname{RefAttn}$ denotes reference attention and $\mathbf{R}_h$ its output for head $h$.
A Content Gate controls each video token's reading strength, while Head-wise Gain scales each head's output.
Using the video query, reference attention output, and global reference features, we compute the gate and candidate residual as
\begin{equation}
\begin{aligned}
g_j&=\sigma\!\left(
f_{\mathrm{gate}}\!\left([
\mathbf{P}_Q\mathbf{Q}_j;
\mathbf{P}_R\mathbf{R}_j;
\mathbf{P}_S\overline{\mathbf{V}}]
\right)\right),\\
\mathbf{D}_{j,h}&=s\,\tanh(\gamma_h)\,g_j\mathbf{R}_{j,h}.
\end{aligned}
\label{eq:reference_gating}
\end{equation}
Here, $\sigma$ is sigmoid, $\overline{\mathbf{V}}$ is the token mean of pre-refinement values $\mathbf{V}$, and $f_{\mathrm{gate}}$ is the gate prediction network.
The learnable projections $\mathbf{P}_Q,\mathbf{P}_R,\mathbf{P}_S$ act on the query, reference attention output, and reference mean, respectively.
Candidate residual $\mathbf{D}_{j,h}$ combines scalar gate $g_j$ shared across heads, learnable head-wise gain $\gamma_h$, and preset reading strength $s$.
The gate uses H3 features to adapt to current content and denoising state.
Initializing the K/V correction output layers and $\gamma_h$ to zero gives a zero initial residual.

We adaptively scale $\mathbf{D}$ to control reference injection and fuse it with the joint attention output,
\begin{equation}
\Delta\mathbf{A}=\lambda\mathbf{D},\quad 0\le\lambda\le1,\quad \widetilde{\mathbf{A}}=\mathbf{A}+\Delta\mathbf{A}.
\label{eq:reference_residual_fusion}
\end{equation}
% $\Delta\mathbf{A}=\lambda\mathbf{D},\quad 0\le\lambda\le1,\quad \widetilde{\mathbf{A}}=\mathbf{A}+\Delta\mathbf{A}$.
The global scale $\lambda$ depends on the current generation state and limits residual magnitude.
The terms $\Delta\mathbf{A}$ and $\widetilde{\mathbf{A}}$ denote the scaled reference residual and fused attention output.
Only rows for video tokens being generated receive $\Delta\mathbf{A}$, before the output projection and subsequent layers.

% Submit the quantitative table after reference-memory construction.
\begin{table*}[tbp]
\centering
\caption{Quantitative comparisons on HOIVG-Bench~\cite{zhou2026omnishow} and AnchorCrafter-test~\cite{xu2024anchorcrafter} (45\,s, A$\rightarrow$B$\rightarrow$A), and EasySwitch-bench (60\,s, A$\rightarrow$B$\rightarrow$C$\rightarrow$D). HOIVG-Bench and EasySwitch-bench contain 9 and 12 interactions per video, respectively. \textbf{Bold} and \underline{underlined} values mark the best and second-best results per metric within each dataset. Arrows indicate the preferred direction.}
\label{tab:quantitative_comparison}
\par
\renewcommand{\arraystretch}{1.05}
\resizebox{\textwidth}{!}{%
\begin{tabular}{lccccccccccc}
\toprule
\multirow{2}{*}{Method} & \multicolumn{1}{c}{Text Align.} & & \multicolumn{4}{c}{Reference Consistency} & & \multicolumn{4}{c}{Video Quality} \\
\cmidrule(lr){2-2}\cmidrule(lr){4-7}\cmidrule(lr){9-12}
 & TA\,$\uparrow$ & & FaceSim\,$\uparrow$ & NexusScore\,$\uparrow$ & CLIP\,$\uparrow$ & DINO\,$\uparrow$ & & AES\,$\uparrow$ & IQA\,$\uparrow$ & VQ\,$\uparrow$ & MQ\,$\uparrow$ \\
\midrule
\multicolumn{12}{c}{\textbf{HOIVG-Bench}~\cite{zhou2026omnishow}} \\
\addlinespace[2pt]
JoyAI-Video-Edit~\cite{xiao2026joyai} & 0.7382 &  & 0.7917 & 0.3944 & 0.4077 & 0.1625 &  & 0.5075 & 0.7222 & 9.0307 & 5.3490 \\
LiveAvatar~\cite{huang2025liveavatar} & 0.5823 &  & 0.6114 & 0.3701 & 0.3865 & 0.1655 &  & 0.5234 & 0.7277 & 9.0776 & 5.2743 \\
FastH3 Omni 8-Step~\cite{fastvideo_fasth3_omni} & \underline{0.7658} &  & 0.8139 & 0.4173 & 0.5215 & \underline{0.4257} &  & 0.5243 & 0.7366 & 9.6986 & 5.3553 \\
MiniMax-H3 Ref2VA~\cite{minimax_h3} & 0.7315 &  & 0.8317 & 0.4258 & \underline{0.5483} & 0.4235 &  & \underline{0.5323} & 0.7422 & \underline{9.7508} & \underline{5.6836} \\
TaoMate-R1~\cite{gan2026taomate} & 0.7642 &  & \underline{0.8451} & \underline{0.4298} & 0.4179 & 0.2521 &  & 0.5258 & \underline{0.7524} & 9.5333 & 5.3289 \\
\addlinespace[1pt]
\rowcolor[rgb]{0.901961,0.933333,0.968627}
EasySwitch & \textbf{0.7928} &  & \textbf{0.8614} & \textbf{0.4662} & \textbf{0.5886} & \textbf{0.5244} &  & \textbf{0.5349} & \textbf{0.7537} & \textbf{9.7644} & \textbf{5.7715} \\
\midrule
\multicolumn{12}{c}{\textbf{AnchorCrafter-test}~\cite{xu2024anchorcrafter}} \\
\addlinespace[2pt]
AnchorCrafter~\cite{xu2024anchorcrafter} & -- &  & 0.7343 & 0.4557 & 0.5122 & 0.2668 &  & 0.4976 & 0.7020 & 9.3217 & 4.8238 \\
JoyAI-Video-Edit~\cite{xiao2026joyai} & 0.7359 &  & 0.7796 & 0.4765 & 0.4896 & 0.0221 &  & 0.5187 & 0.7209 & 9.6748 & 4.9066 \\
LiveAvatar~\cite{huang2025liveavatar} & 0.5334 &  & 0.7978 & 0.4844 & 0.4292 & 0.2056 &  & 0.4805 & 0.7181 & 9.7003 & 4.9510 \\
FastH3 Omni 8-Step~\cite{fastvideo_fasth3_omni} & 0.7452 &  & 0.8011 & 0.4929 & 0.5736 & 0.4321 &  & 0.5324 & 0.7235 & 9.1358 & 5.0329 \\
MiniMax-H3 Ref2VA~\cite{minimax_h3} & 0.7496 &  & \underline{0.8057} & 0.4925 & \underline{0.6152} & \underline{0.4730} &  & 0.5322 & \underline{0.7269} & 9.7335 & 5.0533 \\
TaoMate-R1~\cite{gan2026taomate} & \underline{0.7507} &  & 0.8018 & \underline{0.4971} & 0.4655 & 0.3023 &  & \underline{0.5371} & 0.7236 & \underline{9.7444} & \underline{5.1054} \\
\addlinespace[1pt]
\rowcolor[rgb]{0.901961,0.933333,0.968627}
EasySwitch & \textbf{0.7564} &  & \textbf{0.8095} & \textbf{0.5312} & \textbf{0.6340} & \textbf{0.5118} &  & \textbf{0.5411} & \textbf{0.7292} & \textbf{9.9129} & \textbf{5.1377} \\
\midrule
\multicolumn{12}{c}{\textbf{EasySwitch-bench}} \\
\addlinespace[2pt]
JoyAI-Video-Edit~\cite{xiao2026joyai} & 0.7075 &  & 0.7800 & 0.3605 & 0.5119 & 0.1692 &  & 0.5653 & 0.7605 & 9.3593 & 5.1798 \\
LiveAvatar~\cite{huang2025liveavatar} & 0.5514 &  & 0.6204 & 0.3581 & 0.4503 & 0.0969 &  & 0.5459 & 0.7631 & 9.5799 & 5.0247 \\
FastH3 Omni 8-Step~\cite{fastvideo_fasth3_omni} & 0.8377 &  & 0.8026 & 0.4288 & \underline{0.6078} & \underline{0.4789} &  & 0.5499 & 0.7680 & 10.5579 & 5.5065 \\
MiniMax-H3 Ref2VA~\cite{minimax_h3} & \underline{0.8410} &  & 0.8016 & 0.4541 & 0.5957 & 0.4772 &  & 0.5690 & 0.7667 & \underline{10.6838} & \underline{5.7255} \\
TaoMate-R1~\cite{gan2026taomate} & 0.8388 &  & \underline{0.8256} & \underline{0.4592} & 0.5366 & 0.3398 &  & \underline{0.5707} & \underline{0.7699} & 10.4474 & 5.6955 \\
\addlinespace[1pt]
\rowcolor[rgb]{0.901961,0.933333,0.968627}
EasySwitch & \textbf{0.8477} &  & \textbf{0.8573} & \textbf{0.4863} & \textbf{0.6362} & \textbf{0.5367} &  & \textbf{0.5783} & \textbf{0.7782} & \textbf{10.7582} & \textbf{5.8232} \\
\bottomrule
\end{tabular}%
}
\end{table*}

% Queue the ablation visuals before the remaining methodology and experiments.
\begin{table*}[tbp]
\centering
\caption{Ablation study of EasySwitch on EasySwitch-bench, covering reference conditioning, Persistent Reference Memory, the Content-Adaptive Reference Modulator, and the training strategy. \textbf{Bold} indicates the best result in each column.}
\label{tab:ablation_results}
\par
\renewcommand{\arraystretch}{1.05}
\resizebox{\textwidth}{!}{%
\begin{tabular}{lccccccccccc}
\toprule
\multirow{2}{*}{Method} & \multicolumn{1}{c}{Text Align.} & & \multicolumn{4}{c}{Reference Consistency} & & \multicolumn{4}{c}{Video Quality} \\
\cmidrule(lr){2-2}\cmidrule(lr){4-7}\cmidrule(lr){9-12}
 & TA\,$\uparrow$ & & FaceSim\,$\uparrow$ & NexusScore\,$\uparrow$ & CLIP\,$\uparrow$ & DINO\,$\uparrow$ & & AES\,$\uparrow$ & IQA\,$\uparrow$ & VQ\,$\uparrow$ & MQ\,$\uparrow$ \\
\midrule
\rowcolor[rgb]{0.933333,0.952941,0.980392}
\emph{w/o} memory & 0.7003 &  & 0.7952 & 0.3013 & 0.4387 & 0.3296 &  & 0.5649 & 0.7690 & 9.2037 & 5.6028 \\
\rowcolor[rgb]{0.933333,0.952941,0.980392}
Native Conditioning  & 0.8225 &  & 0.8308 & 0.4633 & 0.6158 & 0.5032 &  & 0.5617 & 0.7622 & 9.9802 & 5.7016 \\
\rowcolor[rgb]{0.933333,0.952941,0.980392}
Standard Reference Adapter & 0.8220 &  & 0.8312 & 0.4650 & 0.6141 & 0.5045 &  & 0.5629 & 0.7616 & 9.9937 & 5.7163 \\
\addlinespace[2pt]
\rowcolor[rgb]{0.937255,0.964706,0.956863}
\emph{w/o} modulator & 0.7789 &  & 0.8020 & 0.4583 & 0.5994 & 0.4972 &  & 0.5691 & 0.7710 & 9.5536 & 5.6522 \\
\rowcolor[rgb]{0.937255,0.964706,0.956863}
\emph{w/o} reference refinement & 0.7900 &  & 0.8190 & 0.4681 & 0.6118 & 0.5074 &  & 0.5730 & 0.7745 & 9.9885 & 5.7010 \\
\rowcolor[rgb]{0.937255,0.964706,0.956863}
\emph{w/o} head-wise gain & 0.7940 &  & 0.8158 & 0.4612 & 0.6049 & 0.5007 &  & 0.5735 & 0.7748 & 10.0489 & 5.6766 \\
\rowcolor[rgb]{0.937255,0.964706,0.956863}
\emph{w/o} content gate & 0.8212 &  & 0.8415 & 0.4717 & 0.6198 & 0.5121 &  & 0.5741 & 0.7720 & 10.0901 & 5.7704 \\
\addlinespace[2pt]
\rowcolor[rgb]{0.960784,0.949020,0.972549}
\emph{w/o} $\mathcal L_{\mathrm{ted}}$ & 0.8102 &  & 0.8239 & 0.4644 & 0.6095 & 0.5042 &  & 0.5645 & 0.7708 & 9.8643 & 5.6689 \\
\rowcolor[rgb]{0.960784,0.949020,0.972549}
\emph{w/o} $\mathcal L_{\mathrm{base}}$ & 0.8289 &  & 0.8327 & 0.4765 & 0.6247 & 0.5161 &  & 0.5699 & 0.7720 & 10.1515 & 5.7838 \\
\rowcolor[rgb]{0.960784,0.949020,0.972549}
\emph{w/o} $\mathcal L_{\mathrm{gate}}$ & 0.8342 &  & 0.8446 & 0.4762 & 0.6265 & 0.5165 &  & 0.5761 & 0.7727 & 10.1052 & 5.7881 \\
\midrule
\rowcolor[rgb]{0.901961,0.933333,0.968627}
Full model & \textbf{0.8482} &  & \textbf{0.8567} & \textbf{0.4874} & \textbf{0.6371} & \textbf{0.5377} &  & \textbf{0.5782} & \textbf{0.7794} & \textbf{10.7579} & \textbf{5.8230} \\
\bottomrule
\end{tabular}%
}

\end{table*}

\begin{figure*}[tbp]
    \centering
    \includegraphics[trim=0bp 9bp 0bp 8bp,clip,width=\textwidth]{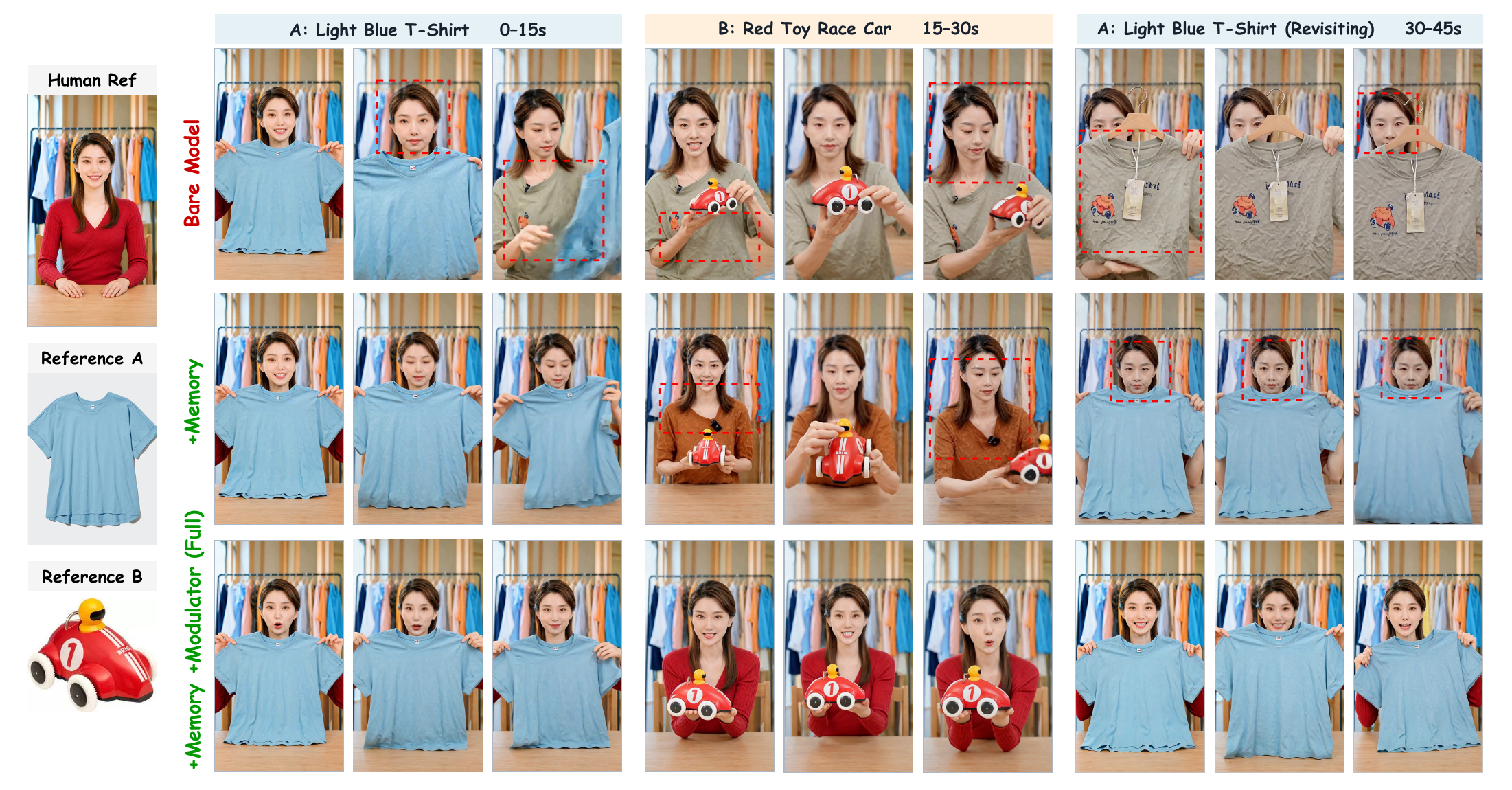}
    \par
    \caption{Qualitative ablation of Persistent Reference Memory and the Content-Adaptive Reference Modulator on an A$\rightarrow$B$\rightarrow$A sequence. From top to bottom, rows compare the base model, the memory-only variant, and full EasySwitch. Red dashed boxes highlight regions with reference appearance drift or unintended changes in the avatar's clothing and facial details across the illustrated sequence.}
    
    \label{fig:ablation_bank_adapter}
\end{figure*}

\subsection{Teacher-Guided Endpoint Distillation}
\label{sec:endpoint_distillation}

To limit interaction latency, we retain the baseline's three-step sampling schedule.
The baseline already supports few-step generation, but the added modulator still needs to learn reference fusion under this schedule.
It needs to preserve the requested subject without disrupting the avatar or background within only three updates.
Standard flow matching supervises instantaneous velocities and does not explicitly match the endpoint of a finite update under this schedule.
Its training states also need not match those produced by the few-step baseline.
Our insight is to align reference fusion with both the baseline's starting states and its update intervals.
Starting from a shared baseline state, we use H3's multi-step endpoint at the next student noise level to supervise one EasySwitch update, as shown in Fig.~\ref{fig:endpoint_distillation}.
This target captures the teacher's accumulated change across the entire update interval.
At step $k$ of chunk $t$, teacher H3 and student EasySwitch share baseline state $\mathbf{x}_{t,k}^{B}$ and generation conditions.
H3 takes multiple small steps to the student's next noise level.
EasySwitch fuses reference features, predicts velocity, and makes one update,
% \begin{equation}
% \widehat{\mathbf{x}}_{t,k+1}
% =\mathbf{x}_{t,k}^{B}
% +\Delta\sigma_k\,\mathbf{v}_{\boldsymbol{\theta},t,k}.
% \label{eq:student_endpoint_update}
% \end{equation}
$\widehat{\mathbf{x}}_{t,k+1}
=\mathbf{x}_{t,k}^{B}
+\Delta\sigma_k\,\mathbf{v}_{\boldsymbol{\theta},t,k}.$
Here, $\boldsymbol{\theta}$ denotes modulator parameters, $\mathbf{v}_{\boldsymbol{\theta},t,k}$ the predicted velocity, and $\widehat{\mathbf{x}}_{t,k+1}$ the next video latent prediction.
The noise levels satisfy $\sigma_k>\sigma_{k+1}$ and $\Delta\sigma_k=\sigma_k-\sigma_{k+1}$; the velocity points toward lower noise.
Baseline states and teacher targets remain fixed during training.
For generated video token $j$, $\widehat{\mathbf{x}}_{t,k+1,j}$, $\mathbf{T}_{t,k+1,j}$, and $\mathbf{B}_{t,k+1,j}$ denote the student, teacher, and baseline next-state features from the same starting state and conditions.
Let $m_j\in[0,1]$ denote the reference subject's soft mask weight from the baseline video, and $C$ the channel count per token.
The reference-guided matching loss aligns subject regions with the teacher endpoint,
\begin{equation}
\mathcal L_{\mathrm{ref}}
=\frac{\sum_jm_j
\left\|\widehat{\mathbf{x}}_{t,k+1,j}-\mathbf{T}_{t,k+1,j}\right\|_2^2}
{C\sum_jm_j}.
\label{eq:reference_matching_loss}
\end{equation}
The base loss matches the baseline in other regions,
\begin{equation}
\mathcal L_{\mathrm{base}}
=\frac{\sum_j(1-m_j)
\left\|\widehat{\mathbf{x}}_{t,k+1,j}-\mathbf{B}_{t,k+1,j}\right\|_2^2}
{C\sum_j(1-m_j)}.
\label{eq:base_preservation_loss}
\end{equation}

For gate supervision, $\mathbf{g}$ and $\mathbf{m}$ collect gate predictions $g_j$ and mask targets $m_j$ only at reliable subject and non-subject tokens, excluding uncertain boundaries.
We use class-balanced binary cross-entropy (BCE),
% \begin{equation}
% \mathcal L_{\mathrm{gate}}
% =\operatorname{BCE}(\mathbf{g},\mathbf{m}).
% \label{eq:gate_supervision_loss}
% \end{equation}
$\mathcal L_{\mathrm{gate}}
=\operatorname{BCE}(\mathbf{g},\mathbf{m}).$
Subject and non-subject terms are normalized by their respective soft-label weight sums and averaged over nonempty terms.
Empty regions contribute zero loss, and masks are used only during training.
The total endpoint distillation loss is
% \begin{equation}
% \mathcal L_{\mathrm{ted}}
% =\mathcal L_{\mathrm{ref}}
% +\lambda_{\mathrm{base}}\mathcal L_{\mathrm{base}}
% +\lambda_{\mathrm{gate}}\mathcal L_{\mathrm{gate}},
% \label{eq:training_objective}
% \end{equation}
$\mathcal L_{\mathrm{ted}}
=\mathcal L_{\mathrm{ref}}
+\lambda_{\mathrm{base}}\mathcal L_{\mathrm{base}}
+\lambda_{\mathrm{gate}}\mathcal L_{\mathrm{gate}},
\label{eq:training_objective}$
where $\lambda_{\mathrm{base}}$ and $\lambda_{\mathrm{gate}}$ are loss weights.

%% file: sec/3_exp.tex
\section{Experiments}
\label{sec:experiments}

\subsection{Datasets and Baselines}
\label{sec:datasets_baselines}
We use AnchorCrafter-400~\cite{xu2024anchorcrafter} as our training dataset.
We evaluate generation quality, reference fidelity, and avatar and background consistency on HOIVG-Bench~\cite{zhou2026omnishow}, AnchorCrafter-test~\cite{xu2024anchorcrafter}, and our EasySwitch-bench benchmark.
We compare EasySwitch with AnchorCrafter~\cite{xu2024anchorcrafter}, TaoMate-R1~\cite{gan2026taomate}, FastH3 Omni 8-Step~\cite{fastvideo_fasth3_omni}, JoyAI-Video-Edit~\cite{xiao2026joyai}, LiveAvatar~\cite{huang2025liveavatar}, and MiniMax-H3 Ref2VA~\cite{minimax_h3}.

\subsection{Implementation Details}
\label{sec:implementation_details}
We train EasySwitch on four NVIDIA H800 80\,GB GPUs using AdamW for 2,700 steps with an effective batch size of 8.
Learning rates are $10^{-4}$ for the modulator's main branch and $10^{-3}$ for head-wise gain, with weight decay 0.01.
We use a 20-step linear warmup followed by cosine decay, with loss weights $\lambda_{\mathrm{base}}$=5 and $\lambda_{\mathrm{gate}}$=0.01.
We set $\eta$=0.1 and $s$=1.
At inference, EasySwitch generates audio-visual chunks using three-step video sampling, guided by incoming user instructions and reference images.
Each interaction produces a 5-second, 124-frame video at $768\times1376$ resolution, with an output frame rate of 24\,fps.

\subsection{Comparison with State-of-the-Art Methods}
\label{sec:sota_comparison}
\emph{Details of EasySwitch-bench, additional results, inference efficiency comparisons, additional analyses, and user studies are provided in the supplementary material.}

\noindent \textbf{Quantitative Comparisons.}
Tab.~\ref{tab:quantitative_comparison} compares EasySwitch with existing methods on HOIVG-Bench, AnchorCrafter-test, and EasySwitch-bench.
Our method achieves better reference consistency, avatar similarity, text alignment, and video quality across all three datasets.
These gains hold across various subject-switching sequences, consistent with our design of persistent reference reuse and content-dependent fusion during reference switching and revisiting.

\noindent \textbf{Qualitative Comparisons.}
Fig.~\ref{fig:qualitative_comparison} compares methods on a 45-second A$\rightarrow$B$\rightarrow$A interaction sequence.
AnchorCrafter keeps displaying B when A is requested again, while LiveAvatar mixes features of the two reference subjects.
FastH3 Omni 8-Step, MiniMax-H3 Ref2VA, and TaoMate-R1 switch subjects but show discrepancies in the doll's shape and the mouse's buttons and logo.
EasySwitch better preserves the doll's appearance when switching to B and restores the mouse's original details when revisiting A, while maintaining avatar and background consistency.
These observations highlight the need to display the requested subject with its original appearance across chunks, consistent with our design goals of persistent reference reuse and content-dependent fusion as interaction conditions evolve.

\EnsureFigureSpace{235pt}
\subsection{Ablation Studies}
\label{sec:ablation_studies}

\begin{wrapfigure}{l}{0.48\textwidth}
    \centering
    \includegraphics[trim=0bp 12bp 0bp 10bp,clip,width=\linewidth]{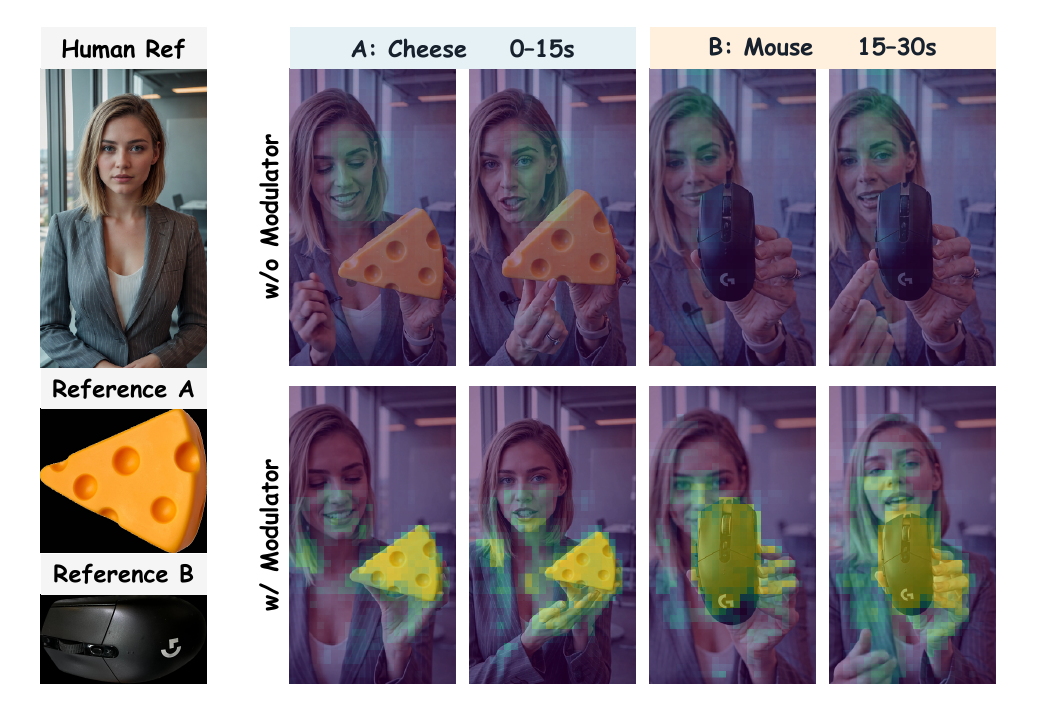}
    \par
    \caption{Attention maps for cheese and mouse without (top) and with (bottom) the Content-Adaptive Reference Modulator.}
    
    \label{fig:attention_visualization}
\end{wrapfigure}
We evaluate persistent reference access, dynamic fusion, and the training strategy on EasySwitch-bench using A$\rightarrow$B$\rightarrow$C$\rightarrow$D$\rightarrow$A sequences, as shown in Tab.~\ref{tab:ablation_results}.

\noindent \textbf{Effect of the Persistent Reference Memory.}
To assess reference reuse, we compare the full model with \emph{w/o} memory.
This variant uses recent history and cached reference features as reference cues.
Removing the memory lowers CLIP and DINO scores and reduces text alignment and visual quality.
These results show the memory's effectiveness in retaining and reusing references across chunks.
We also compare Native Conditioning (NC) and a Standard Reference Adapter (SRA). NC feeds the current reference into the native image-conditioning branch. SRA applies standard cross-attention with video features as queries and reference features as keys and values. It scales the attention output by a content-independent scalar gain before adding it to the video features. The full model outperforms both baselines in reference consistency and avatar similarity.

\noindent \textbf{Effect of the Modulator.}
To assess the modulator and its components, we remove the entire modulator, reference refinement, or head-wise gain.
For \emph{w/o} content gate, we fix the gate output to a constant value and disable its supervision.
Removing the modulator reduces reference fidelity and overall generation quality.
Removing reference refinement or head-wise gain lowers CLIP and DINO alongside visual quality.
Without gate supervision, the learnable gate improves text alignment and reference consistency over the fixed gate.
These results demonstrate the effectiveness of the modulator and its internal design.

\noindent \textbf{Effect of Training Strategy.}
To assess the training strategy, we replace $\mathcal L_{\mathrm{ted}}$ with a standard flow-matching loss, or remove $\mathcal L_{\mathrm{base}}$ or $\mathcal L_{\mathrm{gate}}$ individually.
Replacing $\mathcal L_{\mathrm{ted}}$ reduces reference fidelity, avatar similarity, and visual and motion quality.
Removing $\mathcal L_{\mathrm{base}}$ reduces avatar similarity and reference consistency.
Removing $\mathcal L_{\mathrm{gate}}$ while retaining the learnable content gate reduces reference fidelity and visual quality.
These results support endpoint distillation, base preservation, and gate supervision.

\noindent \textbf{Visual Analysis.}
Fig.~\ref{fig:ablation_bank_adapter} compares the base, memory-only, and full models on an A$\rightarrow$B$\rightarrow$A sequence. When A returns, the base model replaces the light blue T-shirt with a gray-green printed shirt. The memory-only variant restores the original shirt and still alters the avatar's clothing and facial details during switching. The full model reproduces the reference subject while better preserving the avatar's appearance, supporting the separation of persistent reference storage from content-dependent fusion.

\noindent \textbf{Attention Visualization.}
Fig.~\ref{fig:attention_visualization} compares spatial distributions of the same attention type with and without the modulator.
For both cheese and mouse references, responses with the modulator are more pronounced over the reference subject and nearby hand-object interaction regions.
This suggests better spatial alignment between reference information and relevant generation regions in the current video, supporting selective, content-dependent fusion.

%% file: sec/4_conclusion.tex
\section{Conclusion}
\label{sec:conclusion}
We present EasySwitch for reference switching and revisiting in streaming avatar generation by decoupling persistent reference storage from content-dependent reference use.
Persistent Reference Memory retains reference features by ID across chunks, while the Content-Adaptive Reference Modulator selectively fuses them to balance reference fidelity with avatar and background consistency.
Within this framework, teacher-guided endpoint distillation adapts the modulator to few-step streaming generation.
We introduce EasySwitch-bench and evaluate EasySwitch on this benchmark and two public datasets, showing improved reference fidelity, avatar similarity, and visual quality over the evaluated baselines during long-horizon streaming generation.

%% file: sec/X_suppl.tex
\clearpage
\setcounter{page}{1}
\maketitlesupplementary
\appendix

\setcounter{figure}{0}
\setcounter{table}{0}
\renewcommand{\theHfigure}{supp.\arabic{figure}}
\renewcommand{\theHtable}{supp.\arabic{table}}

% Supplement-only contents; section numbers are links, titles and page numbers are plain text.
\section*{Contents}
\begin{enumerate}
    \item[\ref{sec:supp_video_comparisons}.]
    Video Comparisons\dotfill\pageref*{sec:supp_video_comparisons}

    \item[\ref{sec:supp_benchmark}.]
    Benchmark Construction\dotfill\pageref*{sec:supp_benchmark}
    \begin{enumerate}
        \item[\ref{sec:supp_bench_construction}.]
        EasySwitch-bench Construction\dotfill\pageref*{sec:supp_bench_construction}
        \item[\ref{sec:supp_public_datasets}.]
        Continuous Interaction Adaptation\dotfill\pageref*{sec:supp_public_datasets}
        \item[\ref{sec:supp_evaluation_protocols}.]
        Evaluation Protocols\dotfill\pageref*{sec:supp_evaluation_protocols}
    \end{enumerate}

    \item[\ref{sec:supp_efficiency}.]
    Inference Efficiency\dotfill\pageref*{sec:supp_efficiency}
    \begin{enumerate}
        \item[\ref{sec:supp_efficiency_setup}.]
        Evaluation Setup\dotfill\pageref*{sec:supp_efficiency_setup}
        \item[\ref{sec:supp_efficiency_comparison}.]
        Efficiency Comparisons\dotfill\pageref*{sec:supp_efficiency_comparison}
    \end{enumerate}

    \item[\ref{sec:supp_user_study}.]
    User Study\dotfill\pageref*{sec:supp_user_study}
    \begin{enumerate}
        \item[\ref{sec:supp_user_protocol}.]
        Study Protocol\dotfill\pageref*{sec:supp_user_protocol}
        \item[\ref{sec:supp_user_results}.]
        Evaluation Criteria and Results\dotfill\pageref*{sec:supp_user_results}
    \end{enumerate}

    \item[\ref{sec:supp_additional_results}.]
    Additional Experimental Results\dotfill\pageref*{sec:supp_additional_results}
    \begin{enumerate}
        \item[\ref{sec:supp_synchronization}.]
        Audio-Visual Synchronization\dotfill\pageref*{sec:supp_synchronization}
        \item[\ref{sec:supp_120s_quantitative}.]
        Comparison of 120-Second Videos\dotfill\pageref*{sec:supp_120s_quantitative}
        \item[\ref{sec:supp_two_subject_quantitative}.]
        Comparison in the Dual-Subject Setting\dotfill\pageref*{sec:supp_two_subject_quantitative}
    \end{enumerate}
\end{enumerate}

\section{Video Comparisons}
\label{sec:supp_video_comparisons}

To view the side-by-side video comparisons, open the \textbf{index.html} file from the \textbf{EasySwitch video results} folder in a web browser. Click \textbf{Play both} on a comparison card to play the EasySwitch and baseline videos simultaneously.

% Supplementary material; remaining sections retain their existing outlines.
\section{Benchmark Construction}
\label{sec:supp_benchmark}
All compared methods, including EasySwitch, follow the same evaluation protocol within each benchmark.
Due to compatibility constraints of its official pretrained weights, AnchorCrafter \cite{xu2024anchorcrafter} is evaluated only on AnchorCrafter-test\cite{xu2024anchorcrafter}.
\begin{figure*}[tbp]
\centering
\includegraphics[width=\textwidth]{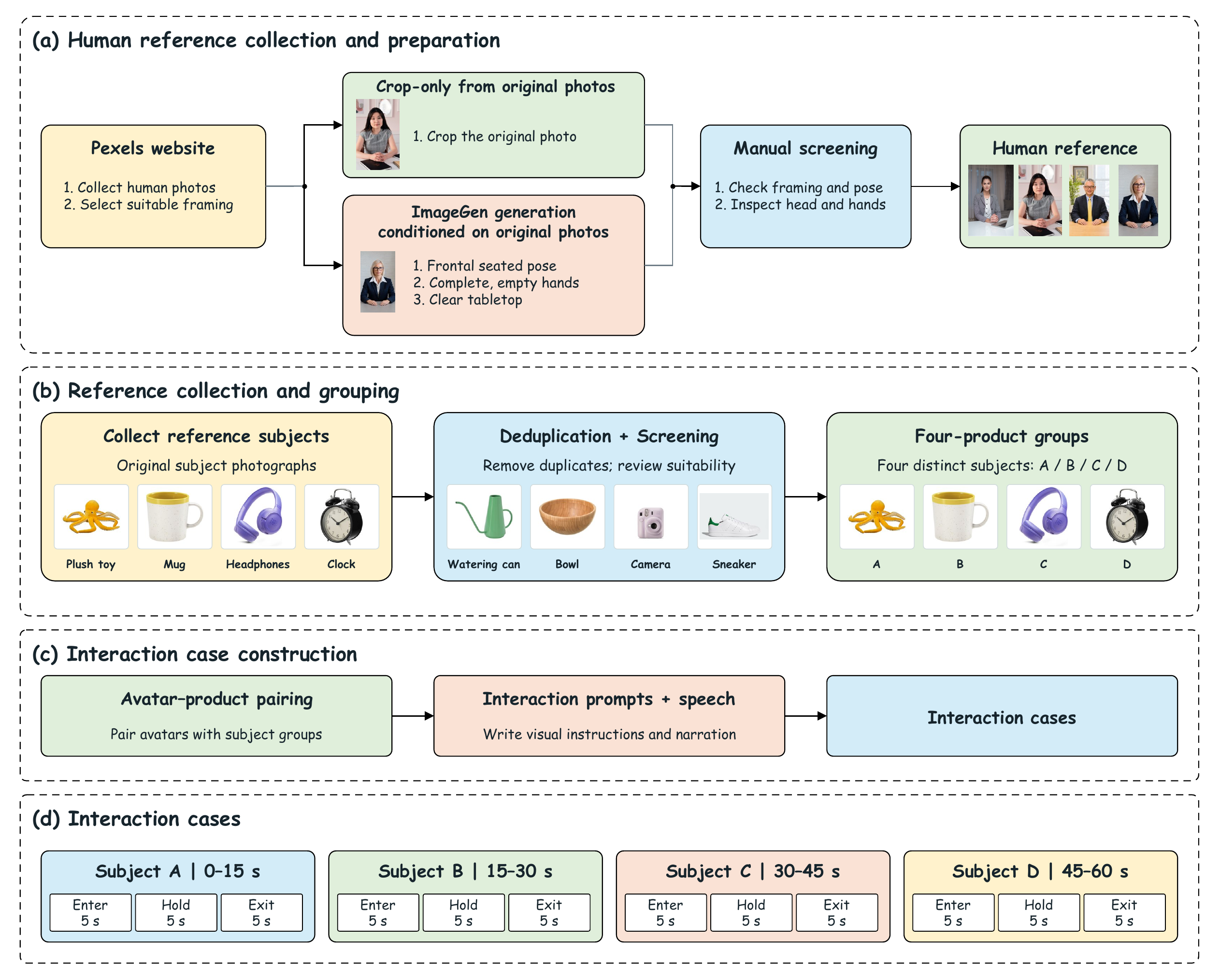}
\caption{Construction pipeline of EasySwitch-bench. Human references are prepared by cropping source photographs or photo-conditioned AI editing and are then manually screened. Product references are deduplicated, screened, and organized into groups of four, then combined with human references, interaction instructions, and narration to form 60s cases. Each case follows reference subjects A$\rightarrow$B$\rightarrow$C$\rightarrow$D, with 5s entry, hold, and exit phases for each subject.}
\label{fig:supp_benchmark_construction}
\end{figure*}

\begin{figure*}[tbp]
\centering
\includegraphics[width=\textwidth]{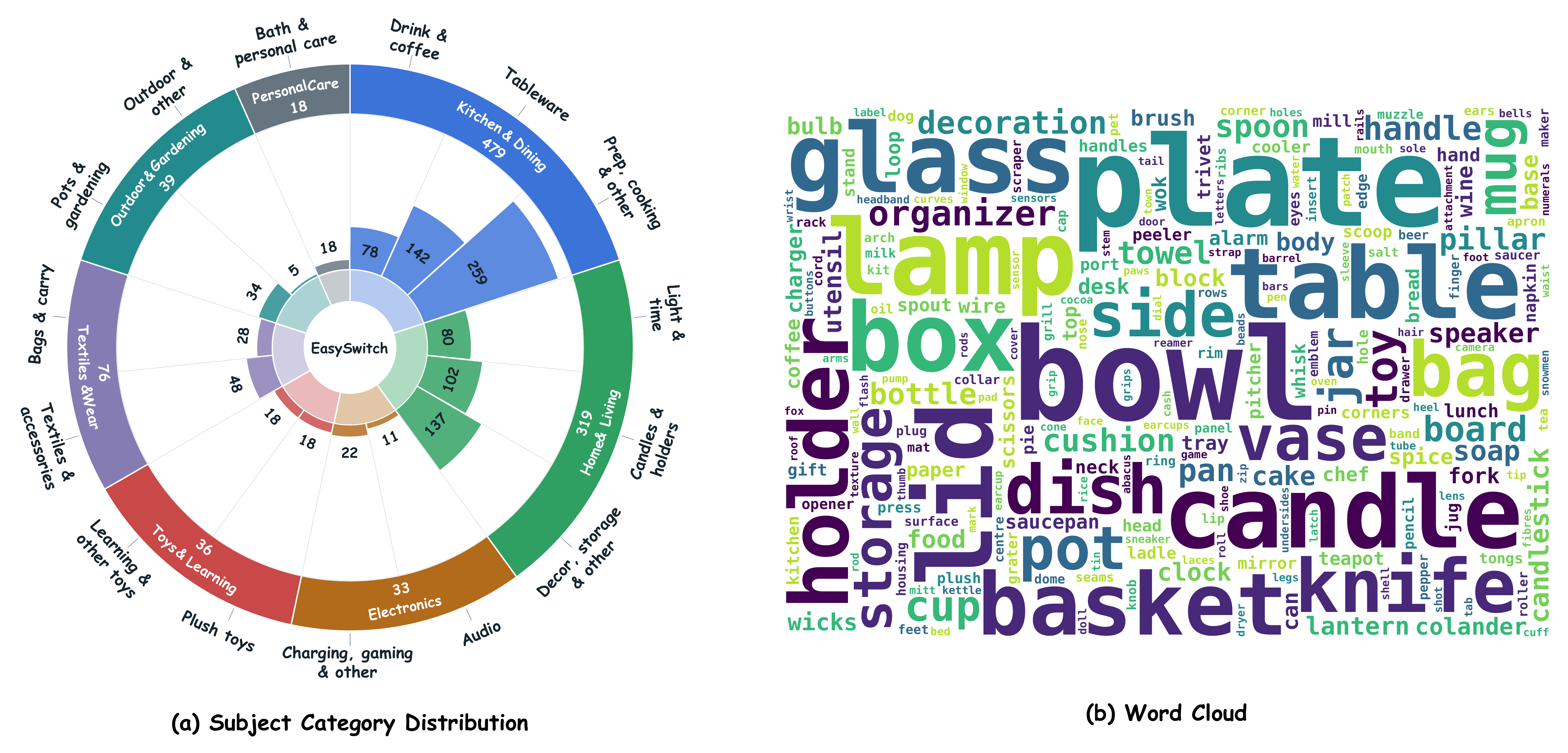}

\caption{Product reference distribution in EasySwitch-bench. Left: the seven primary-use categories and their subcategories for 1,000 product reference images. Right: a word cloud of product descriptions.}
\label{fig:supp_benchmark_distribution}
\end{figure*}

\subsection{EasySwitch-bench Construction}
\label{sec:supp_bench_construction}
% Reference subjects and avatar references; interaction instructions and
% speech text; construction, screening, and benchmark statistics.

We construct EasySwitch-bench to evaluate the entry, sustained presentation, exit, and switching of reference subjects during continuous product interactions with streaming avatars.
The benchmark contains 30 human reference images, 1,000 product reference images, and 500 interaction cases, each specifying a 60-second sequence of 12 consecutive 5-second windows, for a total of 6,000 windows.
As illustrated in Fig.~\ref{fig:supp_benchmark_construction}, the pipeline includes human reference preparation, product reference screening and grouping, and interaction case assembly.
\textbf{\emph{We will publicly release EasySwitch-bench.}}

\noindent\textbf{Human Reference Preparation.}
We collect human photographs from Pexels and prepare reference images through two procedures.
For 20 images, we apply photo-conditioned AI editing to obtain a frontal seated pose with the head, forearms, and hands fully visible, using preservation of facial appearance, hairstyle, and clothing as editing constraints.
Held objects are removed and the foreground tabletop is cleared.
The target composition has a 5:9 portrait aspect ratio with a small portion of tabletop in the foreground.
The remaining 10 images are selected from photographs with suitable framing and prepared solely through rectangular cropping, without AI regeneration, inpainting, facial alteration, background replacement, or completion of body parts outside the original frame.
Both sets are manually screened for framing, pose, and visibility of the head and hands.

\noindent\textbf{Reference Collection and Categorization.}
We collect and screen 1,000 product reference images, remove duplicates using file checksums and decoded-pixel comparisons, and review image suitability.
Based on their primary use, the products are grouped into seven categories: Kitchen \& Dining (479), Home \& Living (319), Textiles \& Wear (76), Outdoors \& Gardening (39), Toys \& Learning (36), Electronics (33), and Personal Care (18).
The category distribution and a word cloud of product descriptions are shown in Fig.~\ref{fig:supp_benchmark_distribution}.

\noindent\textbf{Case Assembly.}
We organize the product references into 250 groups of four distinct products, A, B, C, and D, and pair these groups with human references to form 500 cases.
AI-edited and crop-only photographic references are used in 333 and 167 cases, respectively.
Each case follows reference subjects A$\rightarrow$B$\rightarrow$C$\rightarrow$D, allocating 15s to each subject as consecutive 5s entry, hold, and exit phases.
This schedule distinguishes subject entry, continued presentation, and departure during successive switches.

\subsection{Continuous Interaction Adaptation}
\label{sec:supp_public_datasets}
% Adapt HOIVG-Bench and AnchorCrafter-test to the streaming interaction
% setting; explain sample selection, input preparation, and reference sequences.
We adapt the human and product references from HOIVG-Bench \cite{zhou2026omnishow} and AnchorCrafter-test \cite{xu2024anchorcrafter} into continuous interaction cases, retaining the source assets while reorganizing product presentation instructions and timing.
Each case uses a fixed human reference and follows reference subjects A$\rightarrow$B$\rightarrow$A over 45s, comprising nine consecutive 5s logical windows.
The first presentations of A and B each last 15s and consist of entry, hold, and exit phases.
In the final 15s, the avatar revisits A and keeps it visible to assess reference reuse after an intervening product switch.

\noindent\textbf{HOIVG-Bench.}
We retain the dataset's human references, reference subject images, and descriptions.
The human image from the entry associated with reference subject A serves as the human reference throughout the case.
Reference subject B is selected from another entry.
For B, we retain only descriptions of the reference subject and do not import person-specific information from its source entry.

\noindent\textbf{AnchorCrafter-test.}
We retain the original eight human references and five reference subjects.
For each human reference, we form ordered pairs of distinct reference subjects A and B, yielding 160 derived candidate cases.
The adaptation preserves the appearances of the source person and reference subjects and organizes the references into reference subject switching and revisiting tasks.

\subsection{Evaluation Protocols}
\label{sec:supp_evaluation_protocols}
% Specify video durations, interaction schedules, reference availability,
% metric computation, and aggregation for each evaluated setting.

\noindent\textbf{Text Alignment.}
We use the text alignment score (TA) to measure consistency between generated videos and the corresponding instructions.
VideoAlign scores consecutive 5s windows with their corresponding text, using the normalized outputs of its original implementation.

\noindent\textbf{Reference Consistency.}
FaceSim measures facial similarity between generated videos and the human reference by computing cosine similarity between CurricularFace features from eight uniformly sampled video frames and the reference face.
NexusScore detects and crops subjects in 32 uniformly sampled frames, compares the cropped regions with reference images using GME features, and aggregates multi-subject reference matching scores following the original implementation.
CLIP and DINO measure cosine similarity between generated full frames and the reference subject images corresponding to the current phase, using CLIP ViT-L/14 and DINOv2 ViT-B/14 features, respectively.

\noindent\textbf{Video Quality.}
We evaluate generation quality using the aesthetic score (AES), image quality (IQA), visual quality (VQ), and motion quality (MQ).
AES and IQA use the aesthetic predictor and MUSIQ provided in VBench, respectively.
VQ and MQ are computed by VideoAlign over consecutive 5s windows, using the normalized outputs of its original implementation.

\section{Inference Efficiency}
\label{sec:supp_efficiency}

\subsection{Evaluation Setup}
\label{sec:supp_efficiency_setup}
We evaluate an A$\rightarrow$B$\rightarrow$A sequence on 2 H800 GPUs, generating a 5s video for the requested reference subject in each interaction.
All methods generate videos at $480\times864$ resolution.
Tab.~\ref{tab:supp_efficiency_full} reports results for the complete 15s sequence, including reference subject image encoding time, while Tab.~\ref{tab:supp_efficiency_revisit} reports the final 5s video that revisits A.

We time reference image encoding, denoising, and neural decoding separately.
Total is their sum, and FPS is the nominal number of displayed frames divided by this total.
Avg. is the unweighted arithmetic mean of FaceSim, NexusScore, CLIP, and DINO.

\begin{table*}[tbp]
\centering
\caption{Inference efficiency and reference consistency for a 15s A$\rightarrow$B$\rightarrow$A sequence, including reference image encoding time. $^{\dagger}$ marks the TaoMate-R1 variant that reintroduces the original reference images whenever a new 5s video is generated. Total sums reference encoding, denoising, and decoding; Avg. is the unweighted mean of the four consistency metrics. \textbf{Bold} and \underline{underlined} values indicate the best and second-best results, respectively.}
\label{tab:supp_efficiency_full}
\par
\renewcommand{\arraystretch}{1.05}
\resizebox{\textwidth}{!}{%
\begin{tabular}{lcccccccccccc}
\toprule
\multirow{2}{*}{Method} & \multirow{2}{*}{Steps} & \multicolumn{5}{c}{Inference Efficiency} & & \multicolumn{5}{c}{Reference Consistency} \\
\cmidrule(lr){3-7}\cmidrule(lr){9-13}
 & & \shortstack{Ref. enc. (s)\,$\downarrow$} & \shortstack{Denoising (s)\,$\downarrow$} & \shortstack{Decoding (s)\,$\downarrow$} & Total (s)\,$\downarrow$ & FPS\,$\uparrow$ & & FaceSim\,$\uparrow$ & NexusScore\,$\uparrow$ & CLIP\,$\uparrow$ & DINO\,$\uparrow$ & Avg.\,$\uparrow$ \\
\midrule
LiveAvatar & 4 & 11.554 & \underline{46.915} & 62.461 & 120.929 & 3.101 &  & 0.6207 & 0.3571 & 0.4500 & 0.0966 & 0.3811 \\
FastH3 Omni 8-Step & 8 & 13.695 & 277.175 & \underline{11.492} & 302.362 & 1.191 &  & 0.8022 & 0.4297 & 0.6073 & 0.4784 & 0.5794 \\
MiniMax-H3 Ref2VA & 50 & 14.966 & 857.768 & 80.855 & 953.589 & 0.378 &  & 0.8006 & 0.4536 & 0.5949 & 0.4771 & 0.5816 \\
TaoMate-R1 & 3 & \underline{5.125} & 69.429 & \textbf{9.520} & \underline{84.073} & \underline{4.282} &  & 0.8248 & 0.4599 & 0.5365 & 0.3392 & 0.5401 \\
TaoMate-R1$^{\dagger}$ & 3 & 12.944 & 67.893 & 13.299 & 94.136 & 3.824 &  & \underline{0.8305} & \underline{0.4629} & \underline{0.6149} & \underline{0.5025} & \underline{0.6027} \\
\addlinespace[1pt]
\rowcolor[rgb]{0.901961,0.933333,0.968627}
EasySwitch & 3 & \textbf{2.376} & \textbf{45.751} & 16.671 & \textbf{64.799} & \textbf{5.556} &  & \textbf{0.8569} & \textbf{0.4872} & \textbf{0.6369} & \textbf{0.5368} & \textbf{0.6295} \\
\bottomrule
\end{tabular}%
}
\end{table*}

\begin{table*}[tbp]
\centering
\caption{Inference efficiency and reference consistency when revisiting A in the final 5s video. $^{\dagger}$ marks the TaoMate-R1 variant that reintroduces the original reference images whenever a new 5s video is generated. Total sums reference encoding, denoising, and decoding; Avg. is the unweighted mean of the four consistency metrics. \textbf{Bold} and \underline{underlined} values indicate the best and second-best results, respectively.}
\label{tab:supp_efficiency_revisit}
\par
\renewcommand{\arraystretch}{1.05}
\resizebox{\textwidth}{!}{%
\begin{tabular}{lcccccccccccc}
\toprule
\multirow{2}{*}{Method} & \multirow{2}{*}{Steps} & \multicolumn{5}{c}{Inference Efficiency} & & \multicolumn{5}{c}{Reference Consistency} \\
\cmidrule(lr){3-7}\cmidrule(lr){9-13}
 & & \shortstack{Ref. enc. (s)\,$\downarrow$} & \shortstack{Denoising (s)\,$\downarrow$} & \shortstack{Decoding (s)\,$\downarrow$} & Total (s)\,$\downarrow$ & FPS\,$\uparrow$ & & FaceSim\,$\uparrow$ & NexusScore\,$\uparrow$ & CLIP\,$\uparrow$ & DINO\,$\uparrow$ & Avg.\,$\uparrow$ \\
\midrule
LiveAvatar & 4 & 3.792 & \textbf{14.907} & 20.799 & 39.498 & 3.165 &  & 0.6199 & 0.3577 & 0.4497 & 0.0961 & 0.3809 \\
FastH3 Omni 8-Step & 8 & 4.162 & 89.186 & 3.786 & 97.134 & 1.235 &  & 0.8021 & 0.4294 & 0.6073 & 0.4780 & 0.5792 \\
MiniMax-H3 Ref2VA & 50 & 5.326 & 309.210 & 26.948 & 341.483 & 0.351 &  & 0.8006 & 0.4539 & 0.5947 & 0.4767 & 0.5815 \\
TaoMate-R1 & 3 & \underline{1.519} & 25.269 & \textbf{3.129} & 29.917 & 4.011 &  & 0.8257 & 0.4593 & 0.5361 & 0.3407 & 0.5405 \\
TaoMate-R1$^{\dagger}$ & 3 & 3.447 & 22.639 & \underline{3.741} & \underline{29.827} & \underline{4.023} &  & \underline{0.8307} & \underline{0.4631} & \underline{0.6159} & \underline{0.5038} & \underline{0.6034} \\
\addlinespace[1pt]
\rowcolor[rgb]{0.901961,0.933333,0.968627}
EasySwitch & 3 & \textbf{0.000} & \underline{15.203} & 5.307 & \textbf{20.510} & \textbf{5.851} &  & \textbf{0.8578} & \textbf{0.4868} & \textbf{0.6353} & \textbf{0.5359} & \textbf{0.6290} \\
\bottomrule
\end{tabular}%
}
\end{table*}

\subsection{Efficiency Comparisons}
\label{sec:supp_efficiency_comparison}
Under the evaluated settings, EasySwitch requires 64.799s for the complete sequence, corresponding to 5.556 FPS, compared with 84.073s and 4.282 FPS for continuous TaoMate-R1.
The stage breakdown shows lower reference encoding and denoising costs for EasySwitch.
FastH3 Omni 8-Step and MiniMax-H3 Ref2VA spend most of their time denoising, whereas decoding accounts for the largest share of LiveAvatar's three-stage cost.
EasySwitch achieves the highest throughput among the evaluated methods while maintaining higher reference consistency.

To examine repeated reference processing, we include a TaoMate-R1 variant that reintroduces the original reference images whenever a new 5s video is generated, marked by $^{\dagger}$ in the tables.
Its sequence-level reference encoding time is 12.944s, compared with 5.125s for continuous TaoMate-R1 and 2.376s for EasySwitch.
Relative to this variant, EasySwitch reduces the three-stage total from 94.136s to 64.799s, a reduction of 31.2\%.
When A is revisited, EasySwitch recalls its stored features without re-encoding the reference image, whereas this variant still requires 3.447s for reference encoding.
EasySwitch's revisit total is 20.510s, corresponding to 5.851 FPS.
These results show that persistent reference memory reduces repeated reference encoding overhead.
Compared with EasySwitch, reintroducing the original reference images in every 5s window is less efficient and yields weaker reference consistency.

EasySwitch also achieves higher avatar similarity and reference consistency than the compared methods in both evaluation scopes.
The per-window reference variant achieves higher reference consistency than continuous TaoMate-R1 but remains below EasySwitch.
These observations support persistent reference reuse together with content-dependent fusion for balancing reference fidelity and computational efficiency.

\section{User Study}
\label{sec:supp_user_study}

\subsection{Study Protocol}
\label{sec:supp_user_protocol}
We conduct an anonymous pairwise user study using cases drawn from HOIVG-Bench, AnchorCrafter-test, and EasySwitch-bench. For each case, we pair EasySwitch with one available baseline, such as LiveAvatar, FastH3 Omni 8-Step, MiniMax-H3 Ref2VA, or TaoMate-R1. The two videos are shown side by side at their original playback speed. Method names are hidden, and both the left-right placement of the videos and the question order are randomized.

We report results for four criteria, namely overall preference, object display and switching, object appearance fidelity, and object recall accuracy. Object recall accuracy assesses whether the object shown again in the final segment matches the object initially presented. For each question, respondents can prefer the left video, prefer the right video, indicate a tie, or indicate that they are unsure. For each criterion, we compute the response proportions using all applicable responses as the denominator.

\subsection{Evaluation Criteria and Results}
\label{sec:supp_user_results}

\begin{figure*}[tbp]
\centering
\includegraphics[width=\textwidth]{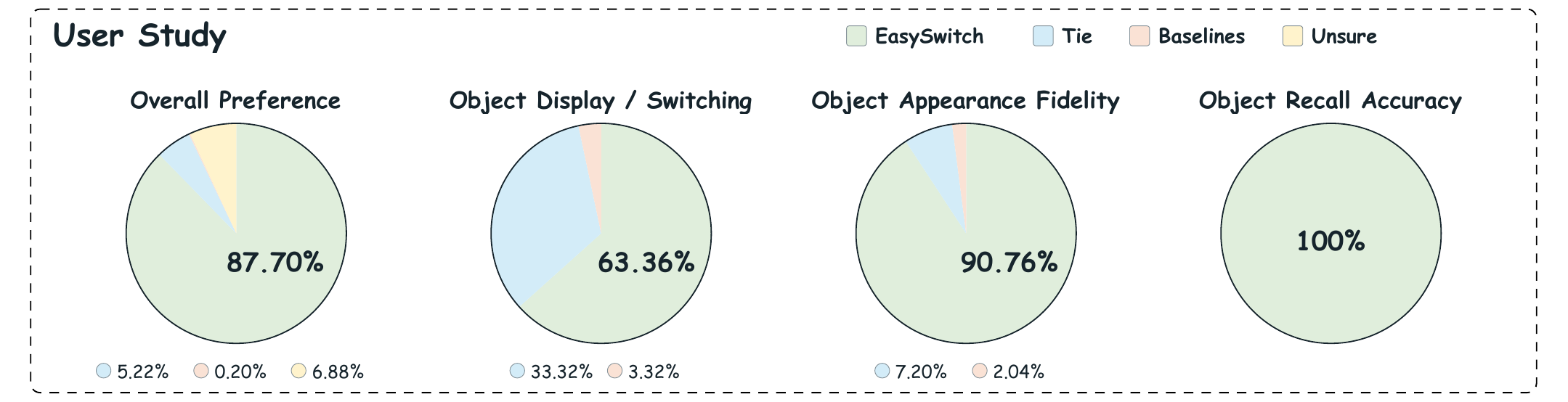}
\caption{Response distributions in the anonymous pairwise user study. From left to right, the pie charts show overall preference, object display and switching, object appearance fidelity, and object recall accuracy. Colors denote preferences for EasySwitch or the baseline, ties, and unsure responses.}
\label{fig:supp_user_study}
\end{figure*}

The questionnaire included 50 distinct video pairs, and 100 people participated in the study. Fig.~\ref{fig:supp_user_study} summarizes response proportions for each criterion in the available survey records. For overall preference, 87.70\% of responses favor EasySwitch, 5.22\% indicate a tie, 0.20\% favor the baseline, and 6.88\% are unsure. For object display and switching, 63.36\% favor EasySwitch, 33.32\% indicate a tie, and 3.32\% favor the baseline. For object appearance fidelity, 90.76\% favor EasySwitch, 7.20\% indicate a tie, and 2.04\% favor the baseline. For object recall accuracy, 100\% of the applicable responses favor EasySwitch.

\section{Additional Experimental Results}
\label{sec:supp_additional_results}

\subsection{Audio-Visual Synchronization}
\label{sec:supp_synchronization}

Tab.~\ref{tab:supp_synchronization} reports Sync-C and Sync-D for the three benchmarks under the same interaction settings as the main comparisons.
EasySwitch ranks second in both metrics on HOIVG-Bench and AnchorCrafter-test.
On EasySwitch-bench, it achieves the best Sync-D and the second-best Sync-C.
These results show competitive audio-visual synchronization during reference switching and revisiting under the evaluated settings.

\EnsureFigureSpace{370pt}
\subsection{Comparison of 120-Second Videos}
\label{sec:supp_120s_quantitative}

\begin{wraptable}{l}{0.48\textwidth}
\centering
\caption{Audio-visual synchronization on HOIVG-Bench, AnchorCrafter-test, and EasySwitch-bench using the same interaction settings as Tab.~\ref{tab:quantitative_comparison} in the main paper. \textbf{Bold} and \underline{underlined} values mark the best and second-best results within each dataset. Arrows indicate the preferred direction, and -- denotes an unreported score.}
\label{tab:supp_synchronization}
\par
\renewcommand{\arraystretch}{1.05}
\resizebox{\linewidth}{!}{%
\begin{tabular}{lcc}
\toprule
\multirow{2}{*}{Method} & \multicolumn{2}{c}{Audio-Visual Sync.} \\
\cmidrule(lr){2-3}
 & Sync-C\,$\uparrow$ & Sync-D\,$\downarrow$ \\
\midrule
\multicolumn{3}{c}{\textbf{HOIVG-Bench}~\cite{zhou2026omnishow}} \\
\addlinespace[2pt]
JoyAI-Video-Edit~\cite{xiao2026joyai} & -- & -- \\
LiveAvatar~\cite{huang2025liveavatar} & 7.2747 & 7.9987 \\
FastH3 Omni 8-Step~\cite{fastvideo_fasth3_omni} & 8.5687 & 7.9454 \\
MiniMax-H3 Ref2VA~\cite{minimax_h3} & 8.5437 & 7.9712 \\
TaoMate-R1~\cite{gan2026taomate} & \textbf{8.6194} & \textbf{7.9174} \\
\addlinespace[1pt]
\rowcolor[rgb]{0.901961,0.933333,0.968627}
EasySwitch & \underline{8.5863} & \underline{7.9236} \\
\midrule
\multicolumn{3}{c}{\textbf{AnchorCrafter-test}~\cite{xu2024anchorcrafter}} \\
\addlinespace[2pt]
AnchorCrafter~\cite{xu2024anchorcrafter} & -- & -- \\
JoyAI-Video-Edit~\cite{xiao2026joyai} & -- & -- \\
LiveAvatar~\cite{huang2025liveavatar} & 6.8531 & 7.9059 \\
FastH3 Omni 8-Step~\cite{fastvideo_fasth3_omni} & 6.9004 & 7.6941 \\
MiniMax-H3 Ref2VA~\cite{minimax_h3} & 7.0564 & 7.5957 \\
TaoMate-R1~\cite{gan2026taomate} & \textbf{7.0985} & \textbf{7.4758} \\
\addlinespace[1pt]
\rowcolor[rgb]{0.901961,0.933333,0.968627}
EasySwitch & \underline{7.0953} & \underline{7.5098} \\
\midrule
\multicolumn{3}{c}{\textbf{EasySwitch-bench}} \\
\addlinespace[2pt]
JoyAI-Video-Edit~\cite{xiao2026joyai} & -- & -- \\
LiveAvatar~\cite{huang2025liveavatar} & 7.9266 & 7.3149 \\
FastH3 Omni 8-Step~\cite{fastvideo_fasth3_omni} & \textbf{8.8907} & 7.5851 \\
MiniMax-H3 Ref2VA~\cite{minimax_h3} & 8.7150 & \underline{7.0544} \\
TaoMate-R1~\cite{gan2026taomate} & 8.5633 & 7.4445 \\
\addlinespace[1pt]
\rowcolor[rgb]{0.901961,0.933333,0.968627}
EasySwitch & \underline{8.7375} & \textbf{7.0518} \\
\bottomrule
\end{tabular}%
}
\end{wraptable}

We compare EasySwitch with TaoMate-R1 on 120s videos to assess whether each method can faithfully present a requested reference subject again after repeated switches.
The evaluation setup is based on the 500 cases in EasySwitch-bench. 
The four subjects are first presented in the order A$\rightarrow$B$\rightarrow$C$\rightarrow$D during the first 60s. They are revisited in the same order during the next 60s, with each stage lasting 15s. To revisit a subject after intervening interactions, the model must select the currently requested subject and preserve its reference appearance.

\begin{figure*}[tbp]
\centering
\includegraphics[width=\textwidth]{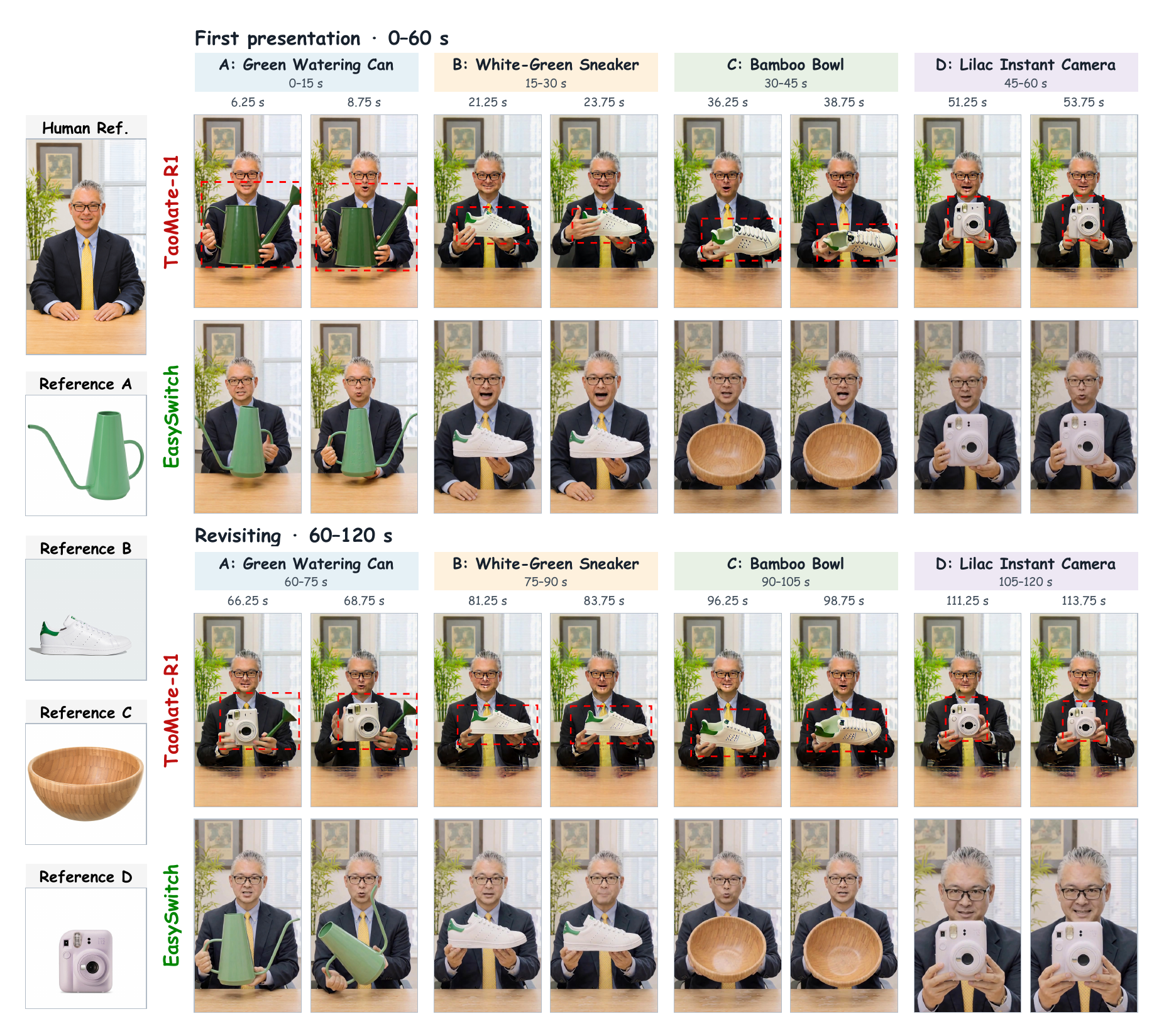}

\caption{Qualitative comparison of reference switching and revisiting over 120s (Case 1). The left shows the human reference and four reference subject images. The upper and lower panels on the right show the first presentation (0--60s) and revisiting (60--120s), respectively. In each panel, the top and bottom rows show TaoMate-R1 and EasySwitch, respectively, with two sampled frames per stage. Red dashed boxes highlight incorrect subjects or appearance deviations.}
\label{fig:supp_120s_case1}
\end{figure*}

\begin{figure*}[tbp]
\centering
\includegraphics[width=\textwidth]{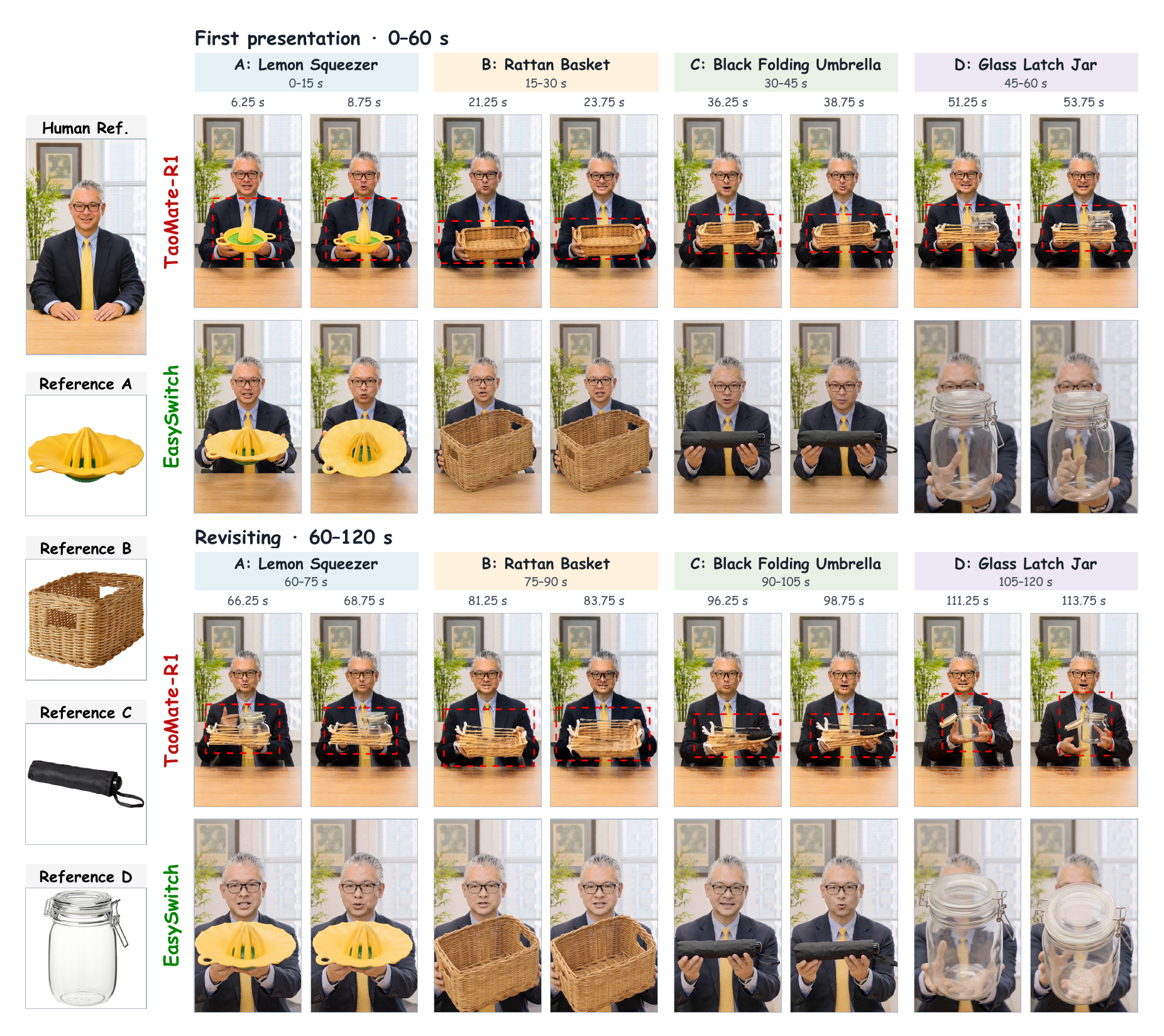}

\caption{Qualitative comparison of reference switching and revisiting over 120s (Case 2). Both rounds present a lemon squeezer, a rattan basket, a black folding umbrella, and a glass latch jar in that order. In each round, the top and bottom rows show TaoMate-R1 and EasySwitch, respectively. Red dashed boxes highlight generation defects, including basket carryover after switching and mixed subject appearances when revisiting.}
\label{fig:supp_120s_case2}
\end{figure*}

\begin{figure*}[tbp]
\centering
\includegraphics[width=\textwidth]{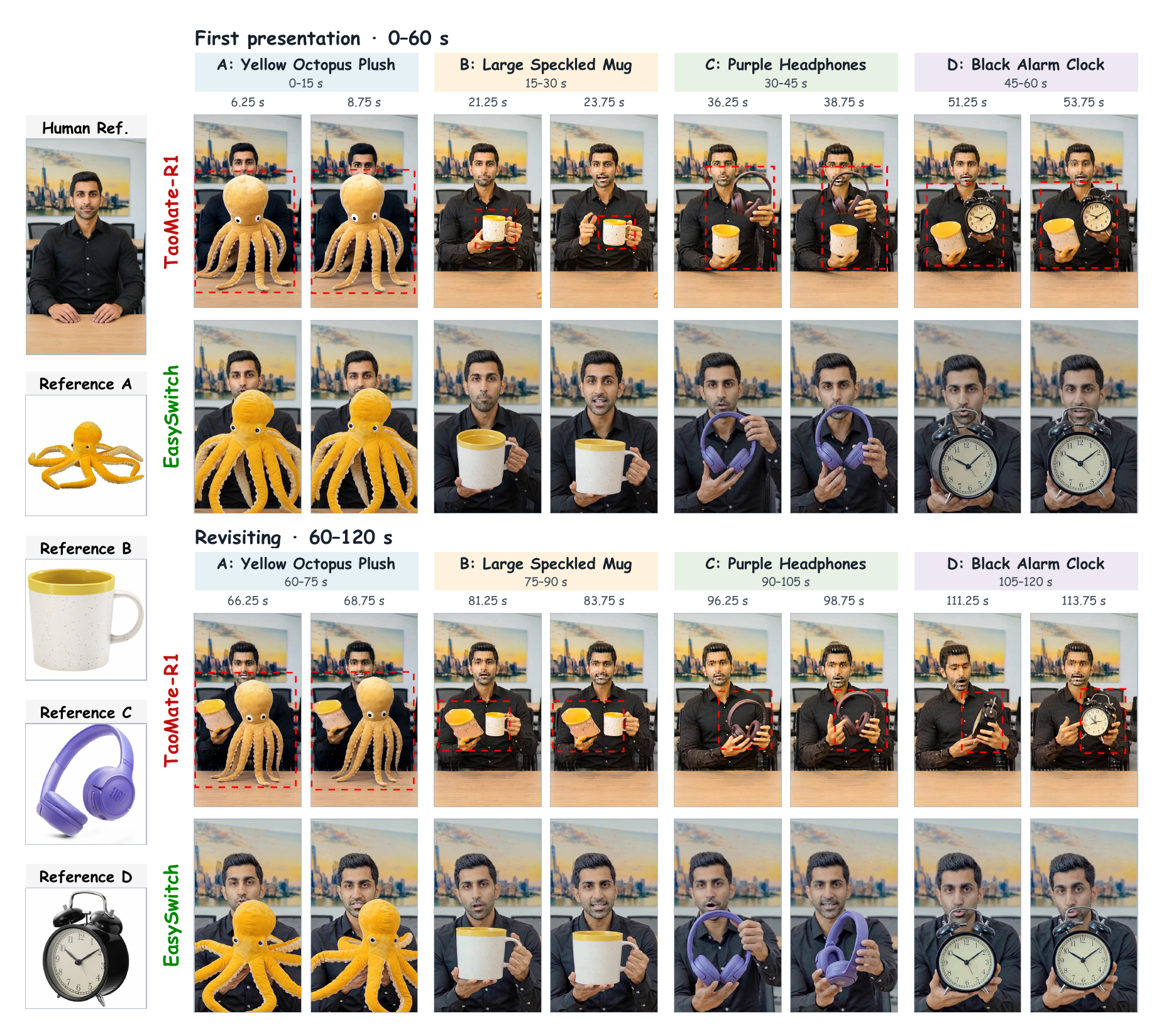}
\caption{Qualitative comparison of reference switching and revisiting over 120s (Case 3). Both rounds present a yellow octopus plush, a speckled mug, purple headphones, and a black alarm clock in that order. In each round, the top and bottom rows show TaoMate-R1 and EasySwitch, respectively. Red dashed boxes highlight generation defects, including mug carryover after switching to the headphones or the alarm clock and deviations from the reference color of the headphones.}
\label{fig:supp_120s_case3}
\end{figure*}

\noindent\textbf{Qualitative Comparison.}
Fig.~\ref{fig:supp_120s_case1}, \ref{fig:supp_120s_case2}, and~\ref{fig:supp_120s_case3} show three cases selected for visual comparison. In Case 1, TaoMate-R1 still generates the sneaker when the bamboo bowl is requested and blends features of the camera into the watering can when revisiting it. In Case 2, the rattan basket remains visible after switching to the folding umbrella and the glass jar. When the lemon squeezer is requested again, TaoMate-R1 produces an object with features of both the basket and the jar. In Case 3, TaoMate-R1 retains the mug when first presenting the headphones and alarm clock, and the headphones deviate from the reference purple when revisited. In the sampled frames, EasySwitch presents the requested subjects more accurately and preserves features such as the shape of the bamboo bowl, the outline of the folding umbrella, and the purple color of the headphones in the second round. These observations suggest that long-horizon switching requires retaining appearance information and selecting which reference features to incorporate according to the current instruction.

\noindent\textbf{Quantitative Comparison.}
Tab.~\ref{tab:supp_120s_comparison} reports the quantitative results. On the same cases, EasySwitch scores higher than TaoMate-R1 on all nine metrics across text alignment, reference consistency, and video quality. TA increases from 0.4054 to 0.6037, while CLIP and DINO rise from 0.5725 and 0.2958 to 0.6535 and 0.5300, respectively. These gains are consistent with the more accurate subject selection and closer appearance matches observed in the qualitative comparisons. FaceSim also increases from 0.6706 to 0.7702, indicating that the generated avatar's face more closely resembles the human reference.

\begin{table}[H]
\centering
\caption{Quantitative comparison of 120s videos on the same cases. Higher is better for all metrics. \textbf{Bold} indicates the best result for each metric.}
\label{tab:supp_120s_comparison}
\par
\renewcommand{\arraystretch}{1.05}
\resizebox{\textwidth}{!}{%
\begin{tabular}{lccccccccccc}
\toprule
\multirow{2}{*}{Method} & \multicolumn{1}{c}{Text Align.} & & \multicolumn{4}{c}{Reference Consistency} & & \multicolumn{4}{c}{Video Quality} \\
\cmidrule(lr){2-2}\cmidrule(lr){4-7}\cmidrule(lr){9-12}
 & TA\,$\uparrow$ &  & FaceSim\,$\uparrow$ & NexusScore\,$\uparrow$ & CLIP\,$\uparrow$ & DINO\,$\uparrow$ &  & AES\,$\uparrow$ & IQA\,$\uparrow$ & VQ\,$\uparrow$ & MQ\,$\uparrow$ \\
\midrule
TaoMate-R1 & 0.4054 &  & 0.6706 & 0.4047 & 0.5725 & 0.2958 &  & 0.5495 & 0.7484 & 8.3744 & 3.5673 \\
\addlinespace[1pt]
\cellcolor[rgb]{0.901961,0.933333,0.968627} EasySwitch & \cellcolor[rgb]{0.901961,0.933333,0.968627}\textbf{0.6037} & \cellcolor[rgb]{0.901961,0.933333,0.968627} & \cellcolor[rgb]{0.901961,0.933333,0.968627}\textbf{0.7702} & \cellcolor[rgb]{0.901961,0.933333,0.968627}\textbf{0.4262} & \cellcolor[rgb]{0.901961,0.933333,0.968627}\textbf{0.6535} & \cellcolor[rgb]{0.901961,0.933333,0.968627}\textbf{0.5300} & \cellcolor[rgb]{0.901961,0.933333,0.968627} & \cellcolor[rgb]{0.901961,0.933333,0.968627}\textbf{0.5687} & \cellcolor[rgb]{0.901961,0.933333,0.968627}\textbf{0.7568} & \cellcolor[rgb]{0.901961,0.933333,0.968627}\textbf{9.1167} & \cellcolor[rgb]{0.901961,0.933333,0.968627}\textbf{3.7745} \\
\bottomrule
\end{tabular}%
}
\end{table}

\begin{table}[H]
\centering
\caption{Quantitative comparison in the dual-subject setting. Higher is better for all metrics. \textbf{Bold} values indicate the best results.}
\label{tab:supp_dual_subject_quantitative}
\par
\renewcommand{\arraystretch}{1.05}
\resizebox{\textwidth}{!}{%
\begin{tabular}{lccccccccccc}
\toprule
\multirow{2}{*}{Method} & \multicolumn{1}{c}{Text Align.} & & \multicolumn{4}{c}{Reference Consistency} & & \multicolumn{4}{c}{Video Quality} \\
\cmidrule(lr){2-2}\cmidrule(lr){4-7}\cmidrule(lr){9-12}
 & TA\,$\uparrow$ & & FaceSim\,$\uparrow$ & NexusScore\,$\uparrow$ & CLIP\,$\uparrow$ & DINO\,$\uparrow$ & & AES\,$\uparrow$ & IQA\,$\uparrow$ & VQ\,$\uparrow$ & MQ\,$\uparrow$ \\
\midrule
TaoMate-R1 & 0.7516 & & 0.7509 & 0.4042 & 0.5677 & 0.4365 & & 0.5234 & 0.7143 & 9.7082 & 4.0689 \\
\addlinespace[1pt]
\cellcolor[rgb]{0.901961,0.933333,0.968627} EasySwitch & \cellcolor[rgb]{0.901961,0.933333,0.968627} \textbf{0.7708} & \cellcolor[rgb]{0.901961,0.933333,0.968627} & \cellcolor[rgb]{0.901961,0.933333,0.968627} \textbf{0.8324} & \cellcolor[rgb]{0.901961,0.933333,0.968627} \textbf{0.4146} & \cellcolor[rgb]{0.901961,0.933333,0.968627} \textbf{0.6225} & \cellcolor[rgb]{0.901961,0.933333,0.968627} \textbf{0.5355} & \cellcolor[rgb]{0.901961,0.933333,0.968627} & \cellcolor[rgb]{0.901961,0.933333,0.968627} \textbf{0.5301} & \cellcolor[rgb]{0.901961,0.933333,0.968627} \textbf{0.7224} & \cellcolor[rgb]{0.901961,0.933333,0.968627} \textbf{10.4451} & \cellcolor[rgb]{0.901961,0.933333,0.968627} \textbf{4.2880} \\
\bottomrule
\end{tabular}%
}
\end{table}

\subsection{Comparison in the Dual-Subject Setting}
\label{sec:supp_two_subject_quantitative}
% Define simultaneous entry and exit requests and the evaluated reference
% subjects; specify per-subject scoring and video-level aggregation.

\begin{figure}[H]
\centering
\includegraphics[width=0.97\textwidth]{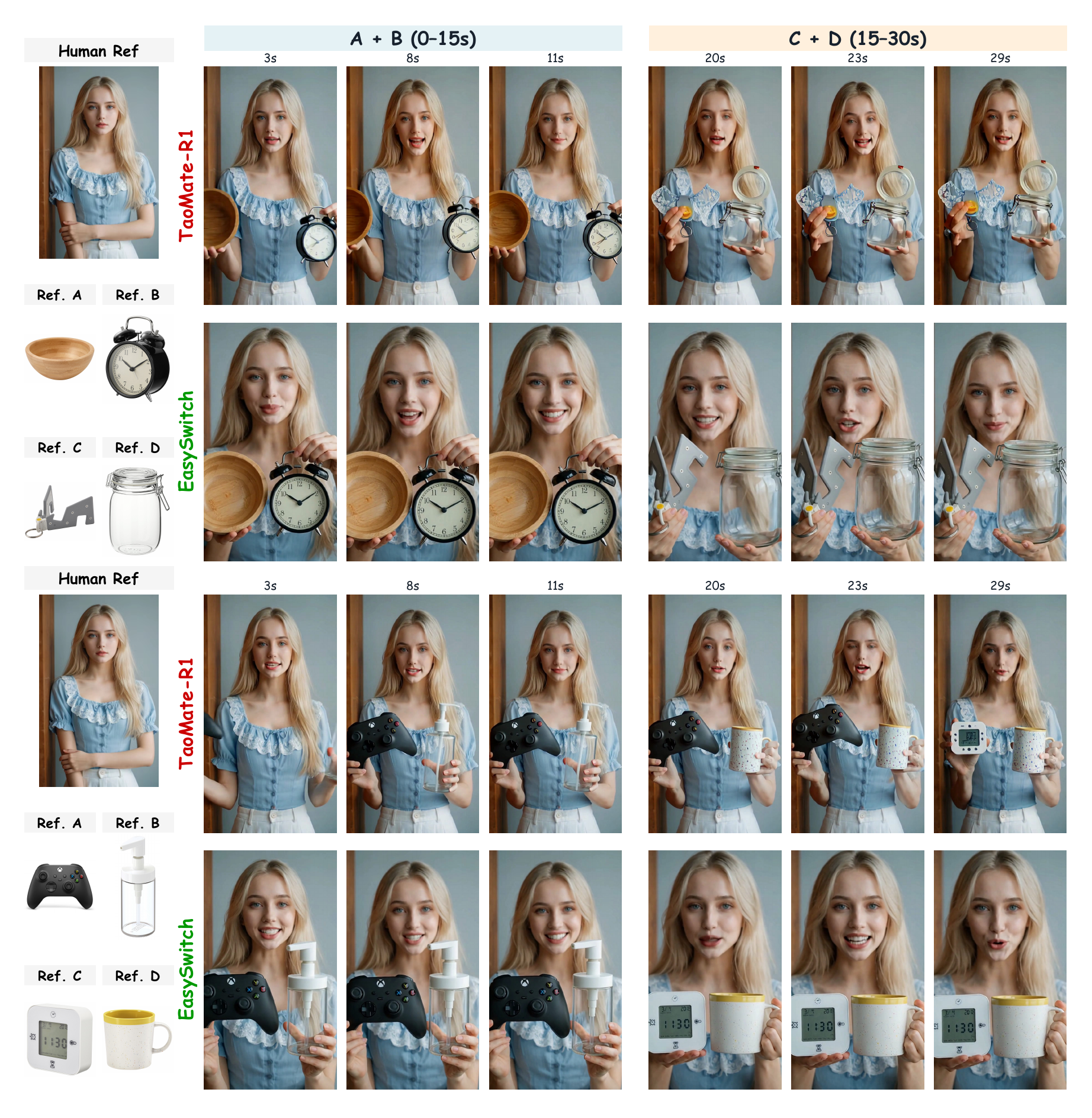}

\caption{Qualitative comparison with two reference subjects entering and leaving the frame simultaneously. Two 30s cases switch from $A+B$ (0--15s) to $C+D$ (15--30s). For each case, the left shows the human reference and four reference subject images; the top and bottom rows on the right show results from TaoMate-R1 and EasySwitch, respectively.}
\label{fig:supp_dual_subject}
\end{figure}

To examine generation when two reference subjects enter and leave the frame simultaneously, we compare EasySwitch with TaoMate-R1, as shown in Fig.~\ref{fig:supp_dual_subject}. The dual-subject evaluation setup comprises 500 cases. Each case uses a fixed human reference from AnchorCrafter-test and a pair of product references from EasySwitch-bench for each phase. Each 30s case presents reference subjects $A+B$ during the first 15s and switches to $C+D$ during the next 15s, with both specified subjects shown together in each phase. Equation~\eqref{eq:reference_conditioning} in the main text describes retrieval for a single subject. In the dual-subject runs, the schedule selects the active pair for each phase. Consider the first phase, when reference subjects A and B first appear together. In Qwen conditioning, the prompt uses image indices to identify the two active subject images. The VAE encodes each input image separately. The resulting sequences are concatenated along the token dimension while preserving the spatial shape of each input, then passed to H3 through its reference conditioning path.

TaoMate-R1 exhibits reference appearance deviations and retains previous subjects during dual-subject switching.
In the first case, after switching to $C+D$, the gray metal tool in reference C is generated as an object with a markedly different appearance.
In the second case, it still displays the game controller from the previous pair at 20s and 23s, rather than presenting the requested digital timer and mug together.
By contrast, EasySwitch displays both corresponding subjects in the sampled frames while better preserving the main appearance features of the wooden bowl and alarm clock, metal tool and glass jar, game controller and pump bottle, and digital timer and mug.
These comparisons indicate that dual-subject interaction requires more than making two references visible together: the displayed subject pair must also follow changing instructions while preserving the new subjects' appearances and reducing remnants of previous subjects.
In the illustrated cases, EasySwitch better balances switching between subject pairs with fidelity to each reference, consistent with our design of persistent reference storage and selective, content-dependent fusion.

\FloatBarrier

We compare EasySwitch with TaoMate-R1 in the dual-subject switching setting. As shown in Tab.~\ref{tab:supp_dual_subject_quantitative}, EasySwitch scores higher than TaoMate-R1 on all nine metrics across text alignment, reference consistency, and video quality.
EasySwitch raises CLIP from 0.5677 to 0.6225 and DINO from 0.4365 to 0.5355, indicating closer visual agreement between the generated frames and the requested reference subjects. NexusScore also improves, consistent with the qualitative observation that EasySwitch better preserves the appearance of both subjects. FaceSim rises from 0.7509 to 0.8324, indicating that the avatar's face more closely resembles the human reference.

%% file: main.bbl
\begin{thebibliography}{45}
\providecommand{\natexlab}[1]{#1}
\providecommand{\url}[1]{\texttt{#1}}
\expandafter\ifx\csname urlstyle\endcsname\relax
  \providecommand{\doi}[1]{doi: #1}\else
  \providecommand{\doi}{doi: \begingroup \urlstyle{rm}\Url}\fi

\bibitem[Chern et~al.(2025)Chern, Hu, Tang, Su, Chern, Deng, and
  Liu]{chern2025livetalk}
Ethan Chern, Zhulin Hu, Bohao Tang, Jiadi Su, Steffi Chern, Zhijie Deng, and
  Pengfei Liu.
\newblock Livetalk: Real-time multimodal interactive video diffusion via
  improved on-policy distillation.
\newblock \emph{arXiv preprint arXiv:2512.23576}, 2025.

\bibitem[Chu et~al.(2026)Chu, Liu, Huang, Liu, Peng, and Zheng]{chu2026unils}
Xuangeng Chu, Ruicong Liu, Yifei Huang, Yun Liu, Yichen Peng, and Bo Zheng.
\newblock Unils: End-to-end audio-driven avatars for unified listening and
  speaking.
\newblock In \emph{Proceedings of the IEEE/CVF Conference on Computer Vision
  and Pattern Recognition}, pages 25142--25152, 2026.

\bibitem[Cui et~al.(2025)Cui, Li, Yao, Zhu, Shang, Cheng, Zhou, Zhu, and
  Wang]{cui2025hallo2}
Jiahao Cui, Hui Li, Yao Yao, Hao Zhu, Hanlin Shang, Kaihui Cheng, Hang Zhou,
  Siyu Zhu, and Jingdong Wang.
\newblock Hallo2: Long-duration and high-resolution audio-driven portrait image
  animation.
\newblock In \emph{International Conference on Learning Representations}, pages
  91659--91671, 2025.

\bibitem[Du et~al.(2026)Du, Li, Qiao, Yu, Zhen, Zhang, Jia, Yang, Yin, and
  Liu]{du2025rap}
Fangyu Du, Taiqing Li, Qian Qiao, Tan Yu, Dingcheng Zhen, Ziwei Zhang, Xu Jia,
  Yang Yang, Shunshun Yin, and Siyuan Liu.
\newblock Rap: Real-time audio-driven portrait animation with video diffusion
  transformer.
\newblock In \emph{ICASSP 2026-2026 IEEE International Conference on Acoustics,
  Speech and Signal Processing (ICASSP)}, pages 1896--1900. IEEE, 2026.

\bibitem[Gan et~al.(2025)Gan, Ren, Zhang, Ye, Xie, Yin, Yuan, Peng, and
  Zhu]{gan2025humandit}
Qijun Gan, Yi Ren, Chen Zhang, Zhenhui Ye, Pan Xie, Xiang Yin, Zehuan Yuan,
  Bingyue Peng, and Jianke Zhu.
\newblock Humandit: Pose-guided diffusion transformer for long-form human
  motion video generation.
\newblock \emph{arXiv preprint arXiv:2502.04847}, 2025.

\bibitem[Gan et~al.(2026)Gan, Zhang, Li, Jin, and Ma]{gan2026taomate}
Qijun Gan, Chenwei Zhang, Xinyang Li, Meiguang Jin, and Junfeng Ma.
\newblock Taomate-r1: Temporal role specialization for streaming
  multi-reference video generation.
\newblock \emph{arXiv preprint arXiv:2611.14307}, 2026.

\bibitem[Guo et~al.(2024)Guo, Zhang, Liu, Zhong, Zhang, Wan, and
  Zhang]{guo2024liveportrait}
Jianzhu Guo, Dingyun Zhang, Xiaoqiang Liu, Zhizhou Zhong, Yuan Zhang, Pengfei
  Wan, and Di Zhang.
\newblock Liveportrait: Efficient portrait animation with stitching and
  retargeting control.
\newblock \emph{arXiv preprint arXiv:2407.03168}, 2024.

\bibitem[He et~al.(2024)He, Liu, Qian, Wang, Hu, Cao, Yan, and
  Zhang]{he2024idanimator}
Xuanhua He, Quande Liu, Shengju Qian, Xin Wang, Tao Hu, Ke Cao, Keyu Yan, and
  Jie Zhang.
\newblock Id-animator: Zero-shot identity-preserving human video generation.
\newblock \emph{arXiv preprint arXiv:2404.15275}, 2024.

\bibitem[Hu(2024)]{hu2024animateanyone}
Li Hu.
\newblock Animate anyone: Consistent and controllable image-to-video synthesis
  for character animation.
\newblock In \emph{Proceedings of the IEEE/CVF conference on computer vision
  and pattern recognition}, pages 8153--8163, 2024.

\bibitem[Huang et~al.(2026)Huang, Guo, Wu, Wang, Huang, Gan, Zhang, Liu, Zhao,
  Chen, et~al.]{huang2025liveavatar}
Yubo Huang, Hailong Guo, Fangtai Wu, Weiqiang Wang, Shijie Huang, Qijun Gan,
  Shifeng Zhang, Lin Liu, Sirui Zhao, Enhong Chen, et~al.
\newblock Live avatar: Streaming real-time audio-driven avatar generation with
  infinite length.
\newblock In \emph{European Conference on Computer Vision}, pages 76--93.
  Springer, 2026.

\bibitem[Ji et~al.(2025)Ji, Hu, Xu, Zhu, Lin, He, Zhang, Luo, Chen, Lin,
  et~al.]{ji2025sonic}
Xiaozhong Ji, Xiaobin Hu, Zhihong Xu, Junwei Zhu, Chuming Lin, Qingdong He,
  Jiangning Zhang, Donghao Luo, Yi Chen, Qin Lin, et~al.
\newblock Sonic: Shifting focus to global audio perception in portrait
  animation.
\newblock In \emph{2025 IEEE/CVF Conference on Computer Vision and Pattern
  Recognition (CVPR)}, pages 193--203. IEEE, 2025.

\bibitem[Jiang et~al.(2025)Jiang, Liang, Yang, Lin, Zhong, and
  Zheng]{jiang2025loopy}
Jianwen Jiang, Chao Liang, Jiaqi Yang, Gaojie Lin, Tianyun Zhong, and Yanbo
  Zheng.
\newblock Loopy: Taming audio-driven portrait avatar with long-term motion
  dependency.
\newblock In \emph{International Conference on Learning Representations}, pages
  15245--15263, 2025.

\bibitem[Ki et~al.(2025)Ki, Min, and Chae]{ki2025float}
Taekyung Ki, Dongchan Min, and Gyeongsu Chae.
\newblock Float: Generative motion latent flow matching for audio-driven
  talking portrait.
\newblock In \emph{2025 IEEE/CVF International Conference on Computer Vision
  (ICCV)}, pages 14699--14710. IEEE, 2025.

\bibitem[Ki et~al.(2026)Ki, Jang, Jo, Yoon, and Hwang]{ki2026avatarforcing}
Taekyung Ki, Sangwon Jang, Jaehyeong Jo, Jaehong Yoon, and Sung~Ju Hwang.
\newblock Avatar forcing: Real-time interactive head avatar generation for
  natural conversation.
\newblock \emph{arXiv preprint arXiv:2601.00664}, 2026.

\bibitem[Li et~al.(2026{\natexlab{a}})Li, Li, Mei, Xia, Zhu, Wang, and
  Zhu]{li2026hallolive}
Chunyu Li, Jiaye Li, Ruiqiao Mei, Haoyuan Xia, Hao Zhu, Jingdong Wang, and Siyu
  Zhu.
\newblock Hallo-live: Real-time streaming joint audio-video avatar generation
  with asynchronous dual-stream and human-centric preference distillation.
\newblock \emph{arXiv preprint arXiv:2604.23632}, 2026{\natexlab{a}}.

\bibitem[Li et~al.(2025)Li, Zheng, Yang, Chen, and Yang]{li2025ditto}
Tianqi Li, Ruobing Zheng, Minghui Yang, Jingdong Chen, and Ming Yang.
\newblock Ditto: Motion-space diffusion for controllable realtime talking head
  synthesis.
\newblock In \emph{Proceedings of the 33rd ACM International Conference on
  Multimedia}, pages 9704--9713, 2025.

\bibitem[Li et~al.(2026{\natexlab{b}})Li, Pun, Fang, Wang, and
  Cun]{li2026personalive}
Zhiyuan Li, Chi-Man Pun, Chen Fang, Jue Wang, and Xiaodong Cun.
\newblock Personalive! expressive portrait image animation for live streaming.
\newblock In \emph{Proceedings of the IEEE/CVF Conference on Computer Vision
  and Pattern Recognition}, pages 18118--18128, 2026{\natexlab{b}}.

\bibitem[Lin et~al.(2025)Lin, Jiang, Liang, Zhong, Yang, Zheng, and
  Zheng]{lin2025cyberhost}
Gaojie Lin, Jianwen Jiang, Chao Liang, Tianyun Zhong, Jiaqi Yang, Zerong Zheng,
  and Yanbo Zheng.
\newblock Cyberhost: A one-stage diffusion framework for audio-driven talking
  body generation.
\newblock In \emph{International Conference on Learning Representations}, pages
  44090--44112, 2025.

\bibitem[Liu et~al.(2024)Liu, Chen, Fan, Du, Chen, Chen, and
  Yu]{liu2024anitalker}
Tao Liu, Feilong Chen, Shuai Fan, Chenpeng Du, Qi Chen, Xie Chen, and Kai Yu.
\newblock Anitalker: Animate vivid and diverse talking faces through
  identity-decoupled facial motion encoding.
\newblock In \emph{Proceedings of the 32nd ACM International Conference on
  Multimedia}, pages 6696--6705, 2024.

\bibitem[Low and Wang(2025)]{low2025talkingmachines}
Chetwin Low and Weimin Wang.
\newblock Talkingmachines: Real-time audio-driven facetime-style video via
  autoregressive diffusion models.
\newblock \emph{arXiv preprint arXiv:2506.03099}, 2025.

\bibitem[Ma et~al.(2024)Ma, Liu, Wang, Pan, He, Yuan, Zeng, Cai, Shum, Liu,
  et~al.]{ma2024followyouremoji}
Yue Ma, Hongyu Liu, Hongfa Wang, Heng Pan, Yingqing He, Junkun Yuan, Ailing
  Zeng, Chengfei Cai, Heung-Yeung Shum, Wei Liu, et~al.
\newblock Follow-your-emoji: Fine-controllable and expressive freestyle
  portrait animation.
\newblock In \emph{SIGGRAPH Asia 2024 Conference Papers}, pages 1--12, 2024.

\bibitem[Meng et~al.(2025)Meng, Zhang, Li, and Ma]{meng2025echomimicv2}
Rang Meng, Xingyu Zhang, Yuming Li, and Chenguang Ma.
\newblock Echomimicv2: Towards striking, simplified, and semi-body human
  animation.
\newblock In \emph{2025 IEEE/CVF Conference on Computer Vision and Pattern
  Recognition (CVPR)}, pages 5489--5498. IEEE, 2025.

\bibitem[MiniMax(2026)]{minimax_h3}
MiniMax.
\newblock Minimax h3: An open model breaking the boundaries between tasks and
  modalities.
\newblock 2026.

\bibitem[Shen et~al.(2025)Shen, Qiao, Yu, Zhou, Yu, Zhan, Wang, Tao, Yin, and
  Liu]{shen2025soulxflashtalk}
Le Shen, Qian Qiao, Tan Yu, Ke Zhou, Tianhang Yu, Yu Zhan, Zhenjie Wang, Ming
  Tao, Shunshun Yin, and Siyuan Liu.
\newblock Soulx-flashtalk: Real-time infinite streaming of audio-driven avatars
  via self-correcting bidirectional distillation.
\newblock \emph{arXiv preprint arXiv:2512.23379}, 2025.

\bibitem[Song et~al.(2026)Song, He, Zhang, Cheng, He, Guo, Zhang, Li, and
  Jiang]{song2026interactiveavatar}
Quanyue Song, Yishan He, Yanfei Zhang, Shihao Cheng, Zhixiang He, Zhizhi Guo,
  Chi Zhang, Xuelong Li, and Caigui Jiang.
\newblock Interactiveavatar: Real-time streaming video generation for
  consistent and intent-aware avatars.
\newblock In \emph{European Conference on Computer Vision}, pages 680--697.
  Springer, 2026.

\bibitem[Sun et~al.(2026)Sun, Peng, Ma, Chen, Zhou, Zhou, Zhang, Zhang, Zhou,
  Lu, et~al.]{sun2025streamavatar}
Zhiyao Sun, Ziqiao Peng, Yifeng Ma, Yi Chen, Zhengguang Zhou, Zixiang Zhou,
  Guozhen Zhang, Youliang Zhang, Yuan Zhou, Qinglin Lu, et~al.
\newblock Streamavatar: Streaming diffusion models for real-time interactive
  human avatars.
\newblock In \emph{Proceedings of the IEEE/CVF Conference on Computer Vision
  and Pattern Recognition}, pages 10887--10897, 2026.

\bibitem[Tian et~al.(2024)Tian, Wang, Zhang, and Bo]{tian2024emo}
Linrui Tian, Qi Wang, Bang Zhang, and Liefeng Bo.
\newblock Emo: Emote portrait alive generating expressive portrait videos with
  audio2video diffusion model under weak conditions.
\newblock In \emph{European Conference on Computer Vision}, pages 244--260.
  Springer, 2024.

\bibitem[Tian et~al.(2025)Tian, Hu, Wang, Zhang, and Bo]{tian2025emo2}
Linrui Tian, Siqi Hu, Qi Wang, Bang Zhang, and Liefeng Bo.
\newblock Emo2: End-effector guided audio-driven avatar video generation.
\newblock \emph{arXiv preprint arXiv:2501.10687}, 2025.

\bibitem[Wang et~al.(2024)Wang, Tian, Zhang, Guan, Luo, Shen, Jiang, Gu, Han,
  and Yang]{wang2024vexpress}
Cong Wang, Kuan Tian, Jun Zhang, Yonghang Guan, Feng Luo, Fei Shen, Zhiwei
  Jiang, Qing Gu, Xiao Han, and Wei Yang.
\newblock V-express: Conditional dropout for progressive training of portrait
  video generation.
\newblock \emph{arXiv preprint arXiv:2406.02511}, 2024.

\bibitem[Wei et~al.(2024)Wei, Yang, and Wang]{wei2024aniportrait}
Huawei Wei, Zejun Yang, and Zhisheng Wang.
\newblock Aniportrait: Audio-driven synthesis of photorealistic portrait
  animation.
\newblock \emph{arXiv preprint arXiv:2403.17694}, 2024.

\bibitem[Xiao et~al.(2026)Xiao, Dai, Qin, Song, Zhang, Xu, Chen, Li, Zhang,
  Zhang, et~al.]{xiao2026joyai}
Yicheng Xiao, Wenxun Dai, Xinran Qin, Lin Song, Maoquan Zhang, Hang Xu, Yukang
  Chen, Yitong Li, Guohui Zhang, Yuan Zhang, et~al.
\newblock Joyai-video-edit: Real-time open-ended video editing with
  autoregressive diffusion.
\newblock \emph{arXiv preprint arXiv:2608.03974}, 2026.

\bibitem[Xu et~al.(2024{\natexlab{a}})Xu, Li, Su, Shang, Zhang, Liu, Wang, Yao,
  and Zhu]{xu2024hallo}
Mingwang Xu, Hui Li, Qingkun Su, Hanlin Shang, Liwei Zhang, Ce Liu, Jingdong
  Wang, Yao Yao, and Siyu Zhu.
\newblock Hallo: Hierarchical audio-driven visual synthesis for portrait image
  animation.
\newblock \emph{arXiv preprint arXiv:2406.08801}, 2024{\natexlab{a}}.

\bibitem[Xu et~al.(2024{\natexlab{b}})Xu, Chen, Guo, Yang, Li, Zang, Zhang,
  Tong, and Guo]{xu2024vasa}
Sicheng Xu, Guojun Chen, Yu-Xiao Guo, Jiaolong Yang, Chong Li, Zhenyu Zang,
  Yizhong Zhang, Xin Tong, and Baining Guo.
\newblock Vasa-1: Lifelike audio-driven talking faces generated in real time.
\newblock \emph{Advances in Neural Information Processing Systems},
  37:\penalty0 660--684, 2024{\natexlab{b}}.

\bibitem[Xu et~al.(2026{\natexlab{a}})Xu, Li, Li, Yao, Xu, Yu, Yan, and
  Hu]{xu2026referstream}
Shuolin Xu, Guanyuan Li, Boyu Li, Kelu Yao, Xiaogang Xu, Hongchuan Yu,
  Shuicheng Yan, and Xiaobin Hu.
\newblock Referstream: Interactive subject injection for streaming video
  generation.
\newblock \emph{arXiv preprint arXiv:2610.37566}, 2026{\natexlab{a}}.

\bibitem[Xu et~al.(2024{\natexlab{c}})Xu, Zhang, Liew, Yan, Liu, Zhang, Feng,
  and Shou]{xu2024magicanimate}
Zhongcong Xu, Jianfeng Zhang, Jun~Hao Liew, Hanshu Yan, Jia-Wei Liu, Chenxu
  Zhang, Jiashi Feng, and Mike~Zheng Shou.
\newblock Magicanimate: Temporally consistent human image animation using
  diffusion model.
\newblock In \emph{2024 IEEE/CVF Conference on Computer Vision and Pattern
  Recognition (CVPR)}, pages 1481--1490. IEEE, 2024{\natexlab{c}}.

\bibitem[Xu et~al.(2025)Xu, Yu, Zhou, Zhou, Jin, Hong, Ji, Zhu, Cai, Tang,
  et~al.]{xu2025hunyuanportrait}
Zunnan Xu, Zhentao Yu, Zixiang Zhou, Jun Zhou, Xiaoyu Jin, Fa-Ting Hong,
  Xiaozhong Ji, Junwei Zhu, Chengfei Cai, Shiyu Tang, et~al.
\newblock Hunyuanportrait: Implicit condition control for enhanced portrait
  animation.
\newblock In \emph{2025 IEEE/CVF Conference on Computer Vision and Pattern
  Recognition (CVPR)}, pages 15909--15919. IEEE, 2025.

\bibitem[Xu et~al.(2026{\natexlab{b}})Xu, Huang, Cao, Zhang, Cun, Shuai, Wang,
  Bao, and Tang]{xu2024anchorcrafter}
Ziyi Xu, Ziyao Huang, Juan Cao, Yong Zhang, Xiaodong Cun, Qing Shuai, Yuchen
  Wang, Linchao Bao, and Fan Tang.
\newblock Anchorcrafter: Animate cyber-anchors selling your products via
  human-object interacting video generation.
\newblock \emph{IEEE Transactions on Visualization and Computer Graphics},
  2026{\natexlab{b}}.

\bibitem[Zhang et~al.(2025{\natexlab{a}})Zhang, Chen, Su, Ding, Stoica, Liu,
  and Zhang]{fastvideo_fasth3_omni}
Peiyuan Zhang, Yongqi Chen, Runlong Su, Hangliang Ding, Ion Stoica, Zhengzhong
  Liu, and Hao Zhang.
\newblock Fast video generation with sliding tile attention.
\newblock \emph{arXiv preprint arXiv:2502.04507}, 2025{\natexlab{a}}.

\bibitem[Zhang et~al.(2024)Zhang, Zhong, Liu, Chen, Wu, Zeng, Zhan, He, Huang,
  and Zhou]{zhang2025musetalk}
Yue Zhang, Zhizhou Zhong, Minhao Liu, Zhaokang Chen, Bin Wu, Yubin Zeng, Chao
  Zhan, Yingjie He, Junxin Huang, and Wenjiang Zhou.
\newblock Musetalk: Real-time high-fidelity video dubbing via spatio-temporal
  sampling.
\newblock \emph{arXiv preprint arXiv:2410.10122}, 2024.

\bibitem[Zhang et~al.(2025{\natexlab{b}})Zhang, Gu, Wang, Wang, Cheng, Zhu, and
  Zou]{zhang2025mimicmotion}
Yuang Zhang, Jiaxi Gu, Li-Wen Wang, Han Wang, Junqi Cheng, Yuefeng Zhu, and
  Fangyuan Zou.
\newblock Mimicmotion: High-quality human motion video generation with
  confidence-aware pose guidance.
\newblock In \emph{Proceedings of the 42nd International Conference on Machine
  Learning}, pages 74896--74910. PMLR, 2025{\natexlab{b}}.

\bibitem[Zhen et~al.(2025)Zhen, Yin, Qin, Yi, Zhang, Liu, Qi, and
  Tao]{zhen2025teller}
Dingcheng Zhen, Shunshun Yin, Shiyang Qin, Hou Yi, Ziwei Zhang, Siyuan Liu, Gan
  Qi, and Ming Tao.
\newblock Teller: Real-time streaming audio-driven portrait animation with
  autoregressive motion generation.
\newblock In \emph{2025 IEEE/CVF Conference on Computer Vision and Pattern
  Recognition (CVPR)}, pages 21075--21085. IEEE, 2025.

\bibitem[Zheng et~al.(2024)Zheng, Zhang, Guo, Pan, Tan, Lu, Tang, An, and
  Yan]{zheng2024memo}
Longtao Zheng, Yifan Zhang, Hanzhong Guo, Jiachun Pan, Zhenxiong Tan, Jiahao
  Lu, Chuanxin Tang, Bo An, and Shuicheng Yan.
\newblock Memo: Memory-guided diffusion for expressive talking video
  generation.
\newblock \emph{arXiv preprint arXiv:2412.04448}, 2024.

\bibitem[Zhou et~al.(2026)Zhou, Liu, Yang, Li, Lin, Huang, Liu, Gao, Chen, Wen,
  et~al.]{zhou2026omnishow}
Donghao Zhou, Guisheng Liu, Hao Yang, Jiatong Li, Jingyu Lin, Xiaohu Huang,
  Yichen Liu, Xin Gao, Cunjian Chen, Shilei Wen, et~al.
\newblock Omnishow: Unifying multimodal conditions for human-object interaction
  video generation.
\newblock \emph{arXiv preprint arXiv:2604.11804}, 2026.

\bibitem[Zhu et~al.(2026)Zhu, Ge, Lin, Zhang, Liu, Li, Zhang, Song, Liu, and
  Zhang]{zhu2026omniliveavatar}
Lunjie Zhu, Xingtong Ge, Fangyu Lin, Yi Zhang, Zhening Liu, Mengfei Li, Yumeng
  Zhang, Guanglu Song, Yu Liu, and Jun Zhang.
\newblock Omni-liveavatar: Minute-level real-time streaming joint audio-video
  avatar generation.
\newblock \emph{arXiv preprint arXiv:2608.13602}, 2026.

\bibitem[Zhu et~al.(2025)Zhu, Zhang, Rong, Hu, Liang, and Ge]{zhu2025infp}
Yongming Zhu, Longhao Zhang, Zhengkun Rong, Tianshu Hu, Shuang Liang, and
  Zhipeng Ge.
\newblock Infp: Audio-driven interactive head generation in dyadic
  conversations.
\newblock In \emph{2025 IEEE/CVF Conference on Computer Vision and Pattern
  Recognition (CVPR)}, pages 10667--10677. IEEE, 2025.

\end{thebibliography}
